%% file: main.tex
\documentclass[10pt,twocolumn,letterpaper]{article}
\usepackage{cvpr}
\input{preamble}
\usepackage{float,placeins,adjustbox}
\definecolor{cvprblue}{rgb}{0.21,0.49,0.74}
\usepackage[breaklinks,colorlinks,allcolors=cvprblue]{hyperref}
\input{dstar_layout}
\input{authors}
\title{ViMo: Visual-Motion Context for Causal 3D Hand Pose Reconstruction}
\begin{document}
\input{frontmatter}
\input{sec/0_abstract}
\input{sec/1_introduction}

\input{sec/2_related_work}

\input{sec/3_method}

\input{sec/4_experiments}

\input{sec/5_analysis}
\input{sec/5b_query_distribution}
\input{sec/6_conclusion}
\clearpage
\section*{LLM Usage Statement}
ChatGPT and Codex assisted with manuscript drafting and revision, literature lookup, experimental and plotting code.
The authors are responsible for all content.

\input{sec/supplement_start}
\end{document}

%% file: preamble.tex
\usepackage{tabularx,colortbl,microtype,needspace}
\definecolor{paperbluebg}{HTML}{F0F2F7}

%% file: dstar_layout.tex
\definecolor{dstarrule}{HTML}{7EABE8}
\hypersetup{pdftitle={ViMo: Visual-Motion Context for Causal 3D Hand Pose Reconstruction},pdfauthor={Chenglong Zhang, Lijun Guo, Pinhan Fu, Xiaohan Zhang, Chao Zhang, Huaxiong Li, Xianda Guo}}
\makeatletter
\newcommand{\paperTitle}{\@title}
\makeatother

\renewenvironment{abstract}{%
  \centerline{\large\bfseries Abstract}%
  \vspace*{8pt}\noindent\itshape\ignorespaces
}{\par\vspace*{12pt}}

%% file: authors.tex
\newcommand{\paperAuthors}{%
Chenglong Zhang\textsuperscript{1,2}\quad
Lijun Guo\textsuperscript{1}\quad
Pinhan Fu\textsuperscript{1}\quad
Xiaohan Zhang\textsuperscript{2}\\[2pt]
Chao Zhang\textsuperscript{2}\quad
Huaxiong Li\textsuperscript{2,\textdagger}\quad
Xianda Guo\textsuperscript{1,\textdagger}}
\newcommand{\paperAffiliations}{%
\textsuperscript{1}D-Star Robotics\qquad
\textsuperscript{2}Nanjing University}
\newcommand{\paperAuthorNote}{\textsuperscript{\textdagger}Corresponding authors.}

%% file: frontmatter.tex
\twocolumn[{
\begin{minipage}{\textwidth}
\vspace*{-0.5in}
\noindent\includegraphics[width=2.05in]{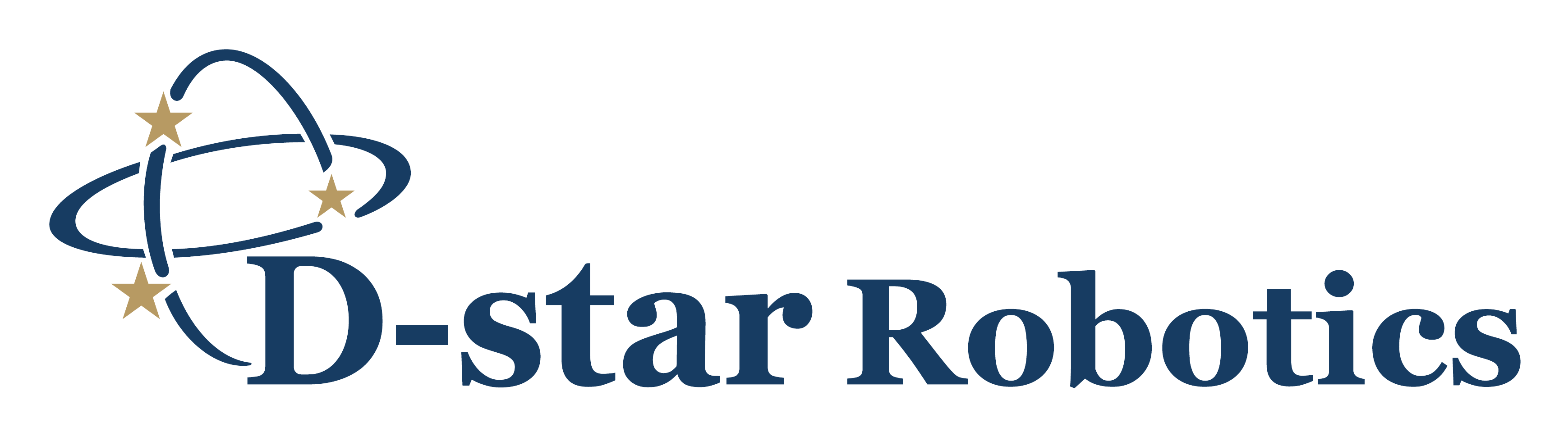}\par
\vspace{7pt}
{\color{dstarrule}\hrule height 0.45pt}
\vspace{17pt}
\begin{center}
{\fontsize{15}{18}\selectfont\bfseries\paperTitle\par}
\vspace{12pt}
{\fontsize{12}{14}\selectfont\paperAuthors\par}
\vspace{4pt}
{\small\paperAffiliations\qquad\paperAuthorNote\par}
\end{center}
\vspace{9pt}
\end{minipage}
}]
\thispagestyle{plain}

%% file: sec/0_abstract.tex
\begin{abstract}
3D hand pose reconstruction provides a geometric basis for understanding hand motion during hand--object interactions. Despite recent progress, reliable reconstruction still faces two challenges:
(1) Occlusion obscures essential visual cues, leaving finger configurations ambiguous and potentially causing errors in joint localization;
(2) Hand and object motion alter the relevance of historical observations, making unselective temporal aggregation prone to misleading corrections.
To this end, a visual--motion context framework for causal 3D hand pose reconstruction, termed ViMo, is proposed to exploit complementary visual evidence across successive observations.
Specifically, historical spatial evidence is retrieved through a compact current-frame query, relating preceding observations to the available visual context.
The retrieved evidence then supplements incomplete current features through a spatially shared residual, preserving their pairwise differences before decoding.
Furthermore, blending the compensated prediction with the current-frame estimate controls the magnitude of temporal correction, balancing pose recovery under occlusion with preservation of reconstruction accuracy.
Experiments demonstrate that ViMo effectively exploits complementary historical evidence to improve 3D hand pose reconstruction.
Code is available at \href{https://github.com/D-Star-Robotics/EgoPose}{\mbox{https://github.com/D-Star-Robotics/EgoPose}}.
\end{abstract}

%% file: sec/1_introduction.tex
\section{Introduction}
\label{sec:introduction}

Human hand movements reveal how people interact with objects, supporting the analysis of manipulation behavior and learning from demonstration~\cite{obman,dexycb,dexmv}.
Accordingly, 3D hand pose reconstruction has attracted considerable attention for its ability to recover joint positions from RGB images, providing an explicit description of relative depth, finger articulation, and overall hand configuration~\cite{zimmermann2017,boukhayma2019}.
Benefiting from advances in visual representation learning, recent methods capture hand appearance and structure more effectively, enabling more accurate pose reconstruction from monocular images~\cite{metro,hamer,hamba}.
Nevertheless, occlusion and changing visibility during object manipulation obscure essential visual cues, making finger configurations ambiguous and potentially causing joint localization errors that reduce the reliability of 3D hand pose reconstruction~\cite{honnotate,handoccnet}.

\input{figures/motivation_block}

To this end, existing approaches improve reconstruction through richer visual representations and structural modeling, combining appearance cues with dependencies among hand joints.
For example, Hand Mesh Recovery (HaMeR)~\cite{hamer} employs a vision transformer~\cite{vit} to learn expressive visual representations, while Hamba~\cite{hamba} introduces graph-guided state-space modeling to capture structural dependencies among hand joints.
Focusing on partially visible hands, HandOccNet~\cite{handoccnet} uses feature-injection and self-enhancement transformers to enrich hand features under occlusion.
Nevertheless, when several connected joints are occluded, the current image may support multiple finger configurations.
Structural priors can favor plausible poses but may not distinguish the actual articulation from these alternatives.

\input{figures/framework_block}

To exploit visual cues missing from the current frame, temporal approaches incorporate preceding observations, as changes in hand and object visibility may reveal finger configurations hidden in the current frame.
Several existing methods have explored different strategies for leveraging temporal information.
For example, SeqHAND~\cite{seqhand} recurrently models temporal dependencies and employs consistency constraints to encourage smooth pose predictions, while H2ONet~\cite{h2onet} uses predicted finger-level occlusion to guide visual feature fusion across frames.
However, temporal proximity does not guarantee relevance: finger configurations may change across frames, while excessive temporal correction can perturb joints already estimated reliably from the current frame.
Accordingly, effective temporal integration requires retrieving complementary historical cues while preserving reliable predictions from the current frame.

Therefore, reliable reconstruction faces two key challenges, as illustrated conceptually in Fig.~\ref{fig:teaser}: (1) \textbf{Occlusion ambiguity}, where missing visual cues leave multiple hand configurations compatible with the current observation; and (2) \textbf{Temporal interference}, where pose and visibility changes can make historical cues inconsistent with the current pose, potentially introducing misleading corrections.
To address these challenges, we propose ViMo, a visual-motion context framework for causal 3D hand pose reconstruction under varying occlusion conditions, as illustrated in Fig.~\ref{fig:framework}.
The visual--motion context retains spatial observations across changing hand configurations, making recently visible regions available for current occlusion compensation.
Motivated by the complementary yet potentially inconsistent nature of historical observations, ViMo retrieves relevant spatial evidence from two preceding frames using a compact current-frame query.
The retrieved context is then incorporated through a shared residual that preserves pairwise differences among current spatial tokens, while prediction fusion controls the extent of temporal correction.
The main contributions are summarized as follows:

\begin{itemize}
    \item \textbf{Visual-motion context.}
    A causal framework retrieves spatial visual evidence from two preceding observations to support current pose reconstruction under occlusion, without accessing any future observations.

    \item \textbf{Asymmetric historical retrieval.}
    An asymmetric reader combines a compact current-frame query with historical spatial tokens and temporal-slot encoding to retrieve complementary visual evidence for pose reconstruction.

    \item \textbf{Controlled residual compensation.}
    A shared historical residual preserves token differences before decoding; fusion regulates correction from the current-frame estimate, thereby limiting interference with reliable predictions.
\end{itemize}

%% file: figures/motivation_block.tex
\begin{figure}[t]
\centering
\includegraphics[width=\columnwidth]{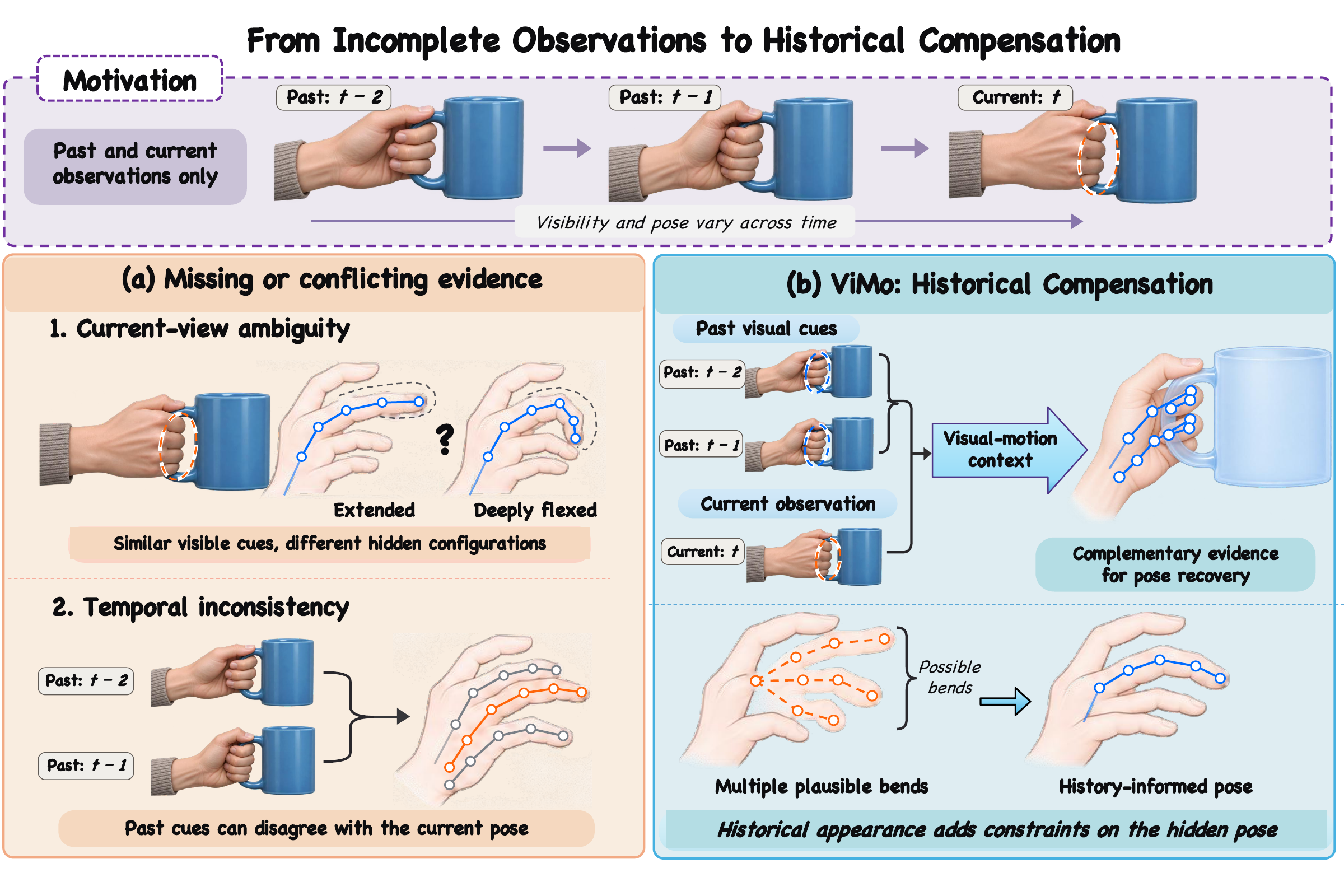}
\caption{\textbf{Motivation for ViMo.} Illustration of occlusion ambiguity and temporal interference. By relating historical appearance to current observations, ViMo exploits complementary evidence to constrain the reconstruction of occluded hand configurations.}
\label{fig:teaser}
\end{figure}

%% file: figures/framework_block.tex
\begin{figure*}[t]
\centering
\includegraphics[width=\textwidth]{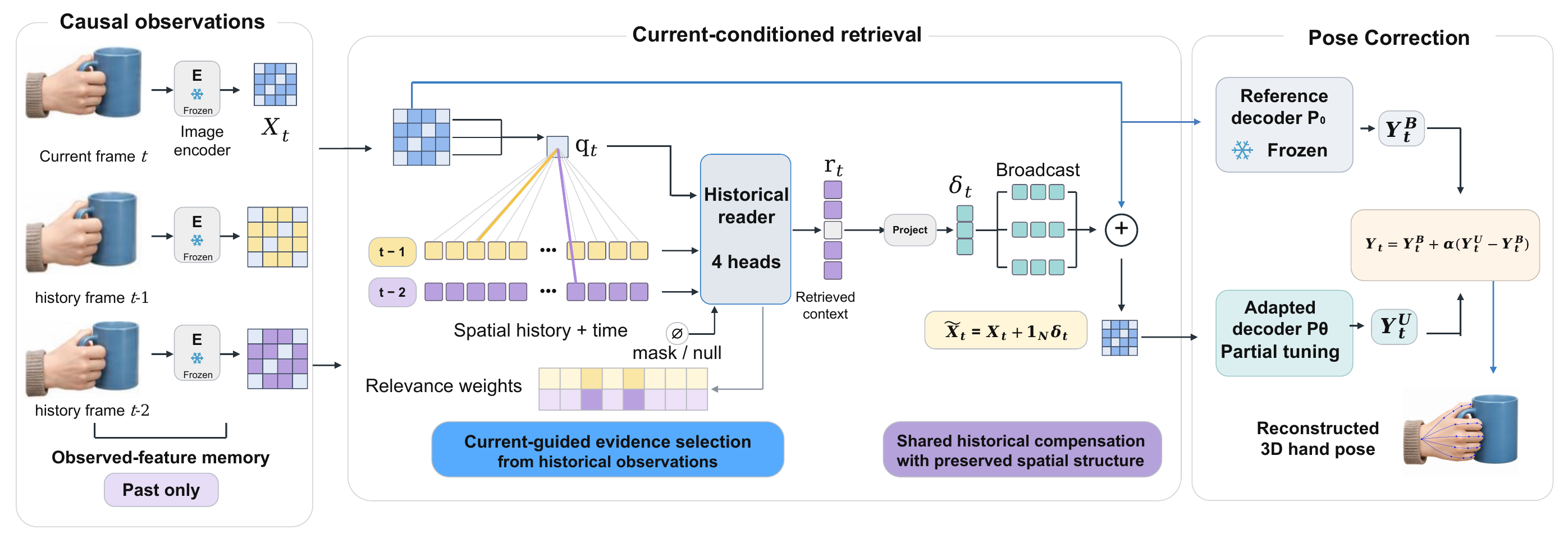}
\caption{\textbf{Overview of ViMo.} A compact current-frame query retrieves spatial evidence from two preceding observations. The retrieved context provides a shared residual for current features, which are processed by a partially adapted decoder. Fusion blends the compensated prediction with the pretrained current-frame estimate to regulate temporal correction.}
\label{fig:framework}
\end{figure*}

%% file: sec/2_related_work.tex
\section{Related Work}

\label{sec:related}

This section reviews existing methods to 3D hand reconstruction, focusing on visual representations, hand structure modeling, and the integration of temporal information.

\noindent\textbf{Image-based 3D Hand Reconstruction.}
Monocular hand reconstruction methods aim to recover 3D hand pose and shape from a single RGB image~\cite{zimmermann2017,boukhayma2019,ge2019}, with annotated datasets such as FreiHAND~\cite{freihand} providing supervision for model training and evaluation.
To improve reconstruction, image-aligned representations~\cite{i2lmeshnet} and joint-aware mesh recovery~\cite{cmr,meshgraphormer} have been explored to preserve spatial and structural information.
HaMeR~\cite{hamer} leverages a vision transformer~\cite{vit} and training data to learn expressive visual representations, while Hamba~\cite{hamba} combines graph learning with bidirectional state-space modeling to capture dependencies among hand joints.
Several methods further improve hand reconstruction through complementary designs. HandOccNet~\cite{handoccnet} enhances feature representations with contextual information, Keypoint Transformer~\cite{keypointtransformer} separates joint localization from identification, and HandOS~\cite{handos} integrates hand detection and mesh reconstruction within a single stage.

Despite advances in visual representation learning and hand-structure modeling, single-image reconstruction remains constrained by the visual evidence available in the current frame and learned structural priors. When several connected joints are occluded, multiple hand configurations may remain compatible with the same visible evidence.

\noindent\textbf{Temporal 3D Hand Reconstruction.}
Temporal information has been exploited in 3D hand reconstruction to improve both feature learning and pose estimation.
Specifically, photometric consistency~\cite{photometric} and time-coherent contrastive learning~\cite{tempclr} leverage video sequences to impose temporal constraints on learned representations.
Meanwhile, other methods incorporate temporal dependencies directly into pose reconstruction. SeqHAND~\cite{seqhand} employs recurrent features and temporal consistency, while temporal transformers~\cite{htt} model cross-frame interactions to improve pose estimation.
Temporal fusion can also exploit additional cues: H2ONet~\cite{h2onet} guides feature fusion using predicted finger-level occlusion, whereas Deformer~\cite{deformer} aligns neighboring meshes through predicted hand deformations.
More structured temporal representations are explored by Pose-Guided Temporal Enhancement~\cite{poseguided}, which uses triplane representations to integrate temporal joint features into dense visual features. Ren et al.~\cite{prior_temporal} further refine pose sequences through prior memory and dynamic temporal convolutions at the joint and hand levels.
At the motion level, motion priors support sequence fitting~\cite{hmp}, while HaWoR~\cite{hawor} and Dyn-HaMR~\cite{dynhamr} incorporate hand and camera motion estimation to reconstruct world-space trajectories.

However, historical observations may become inconsistent with the current pose as hand configurations and visibility change over time. Effective temporal reconstruction therefore requires identifying relevant historical cues and carefully regulating their influence on the current prediction.

%% file: sec/3_method.tex
\section{The Proposed Method}
\label{sec:method}

This section presents ViMo, a causal framework that leverages complementary visual evidence from preceding frames to improve 3D hand pose reconstruction under occlusion while mitigating temporal interference.

\subsection{Spatiotemporal Context Aggregation}
\label{sec:context}
To account for changes in hand pose and visibility, ViMo selectively retrieves complementary spatial evidence from two immediately preceding frames via current-conditioned matching, while preserving their temporal identities.

\noindent\textbf{Visual Query Construction:}
The current hand crop is encoded to extract spatial features and obtain a reference 3D pose, which serves as the baseline prediction for subsequent feature compensation and pose fusion:
\vskip -0.4 cm
\begin{small}
    \begin{align}
        \mathbf X_t=\mathcal E(\mathbf I_t),\qquad
        \mathbf Y_t^B=\mathcal P_0(\mathbf X_t),
        \label{eq:single}
    \end{align}
\end{small}where $\mathbf I_t$ denotes the input crop, and $\mathcal E(\cdot)$ and $\mathcal P_0(\cdot)$ denote the encoder and reference decoder of pretrained HaMeR~\cite{hamer}, respectively.
Both components remain frozen.
The features $\mathbf X_t\in\mathbb R^{N\times C}$ comprise $N$ spatial tokens with $C$ channels, while $\mathbf Y_t^B\in\mathbb R^{21\times3}$ denotes the wrist-relative reference pose.
Initialized from $\mathcal P_0$, the compensated decoder $\mathcal P_\theta$ is partially~adapted during the final stage.

To guide historical retrieval according to the current visual context, the spatial tokens are aggregated into a compact query for matching against historical spatial tokens:
\vskip -0.4 cm
\begin{small}
    \begin{align}
        \mathbf q_t
        =
        \frac{1}{N}\sum_{i=1}^{N}
        \operatorname{LN}_{c}(\mathbf X_{t,i})\mathbf W_q,
        \label{eq:query}
    \end{align}
\end{small}where $\operatorname{LN}_{c}(\cdot)$ denotes layer normalization~\cite{layernorm} applied to each current-frame token, and $\mathbf W_q\in\mathbb R^{C\times d}$ maps each token to the $d$-dimensional query space.
The query $\mathbf q_t$ serves to retrieve historical evidence, while the original spatial tokens $\mathbf X_t$ are preserved for subsequent pose decoding.

\noindent\textbf{Historical Key--Value Encoding:}
To match the current query with historical observations while retaining their spatial details, the historical features are maintained as spatial tokens. Each token is projected into a key for similarity matching and a value for subsequent context aggregation:
\vskip -0.4 cm
\begin{small}
    \begin{align}
        \text{Key:}\quad
        \mathbf k_{\ell,i}
        &=
        \operatorname{LN}_{h}(\mathbf X_{t-\ell,i})\mathbf W_k
        +\mathbf a_\ell,
        \notag\\
        \text{Value:}\quad
        \mathbf v_{\ell,i}
        &=
        \operatorname{LN}_{h}(\mathbf X_{t-\ell,i})\mathbf W_v,
        \label{eq:kv}
    \end{align}
\end{small}where $\ell\in\{1,2\}$ and $i$ index the historical frame and spatial location, respectively.
$\operatorname{LN}_{h}(\cdot)$ normalizes historical tokens with separate parameters, and $\mathbf W_k,\mathbf W_v\in\mathbb R^{C\times d}$ project them into the key and value spaces.
The learned embedding $\mathbf a_\ell\in\mathbb R^{1\times d}$ is added to each key to encode the temporal identity of its corresponding frame, enabling the matching process to distinguish historical observations from different time steps.
To preserve the correspondence between matching keys and values, they are stacked in the same temporal and spatial order to form $\mathbf K_t$ and $\mathbf V_t$, respectively.

\noindent\textbf{Attention-Based Context Aggregation:}
To provide a zero-content alternative, a null token with zero key and value is appended to the encoded history, yielding $\mathbf K_t,\mathbf V_t\in\mathbb R^{(2N+1)\times d}$.
Consequently, attention can assign weight to the zero-valued option rather than relying exclusively on historical visual features. Multi-head attention~\cite{attention} then measures the relevance of historical tokens to the current query and aggregates their associated values:
\vskip -0.4 cm
\begin{small}
    \begin{align}
        \mathbf A_t^{(h)}
        &=
        \operatorname{softmax}\!\left(
        \frac{\mathbf q_t^{(h)}
        \bigl(\mathbf K_t^{(h)}\bigr)^\top}{\sqrt{d_h}}
        +\mathbf M_t
        \right),
        \notag\\
        \mathbf r_t^{(h)}
        &=
        \mathbf A_t^{(h)}\mathbf V_t^{(h)},
        \label{eq:attention}
    \end{align}
\end{small}where $h$ indexes the $H$ attention heads and $d_h=d/H$ denotes the channel dimension of each head.
Specifically, the mask $\mathbf M_t$ assigns $-\infty$ to unavailable history slots and zero to available tokens and the null token.
The head-specific context vectors are then concatenated to form $\mathbf r_t=\operatorname{Concat}_{h}(\mathbf r_t^{(h)})\in\mathbb R^{1\times d}$.
And the concatenated vector serves as a compact global summary of the selected complementary historical evidence for residual compensation, whereas the original current-frame spatial features $\mathbf X_t$ retain their individual spatial details for subsequent pose decoding.

\subsection{Residual Compensation and Prediction Fusion}
\label{sec:compensation}

The retrieved context complements current-frame features through a shared residual that preserves pairwise token differences. The compensated pose is then fused with the original estimate to regulate temporal correction.

\noindent\textbf{Shared Residual Compensation:}
To preserve pairwise spatial differences, the historical context $\mathbf r_t$ is projected into a shared channel residual and added to each token:
\vskip -0.4 cm
\begin{small}
    \begin{align}
        \boldsymbol\delta_t
        =\mathbf r_t\mathbf W_o,\qquad
        \widetilde{\mathbf X}_t
        =\mathbf X_t+\mathbf 1_N\boldsymbol\delta_t,
        \label{eq:residual}
    \end{align}
\end{small}where $\mathbf W_o\in\mathbb R^{d\times C}$ maps the retrieved context to the channel residual $\boldsymbol\delta_t\in\mathbb R^{1\times C}$, and $\mathbf 1_N\in\mathbb R^{N\times1}$ broadcasts it across all spatial tokens. Consequently, the pairwise differences between any two compensated tokens satisfy:
\vskip -0.4 cm
\begin{small}
    \begin{align}
        \widetilde{\mathbf X}_{t,i}
        -\widetilde{\mathbf X}_{t,j}
        =
        \mathbf X_{t,i}-\mathbf X_{t,j},
        \label{eq:spatial_difference}
    \end{align}
\end{small}where $i$ and $j$ index spatial positions.
As the shared residual cancels in pairwise subtraction, historical information is incorporated without altering spatial-token differences.

\noindent\textbf{Compensated Pose Decoding:}
The compensated features are decoded to obtain an updated 3D hand pose:
\vskip -0.4 cm
\begin{small}
    \begin{align}
        \mathbf Y_t^U
        =
        \mathcal P_\theta(\widetilde{\mathbf X}_t),
        \label{eq:compensated_pose}
    \end{align}
\end{small}where $\mathbf Y_t^U$ denotes the compensated 3D pose prediction and $\mathcal P_\theta$ is initialized from the reference decoder $\mathcal P_0$.
During the final training stage, only the last transformer block and the MANO~\cite{mano} pose and shape heads are adapted, allowing the decoder to accommodate compensated features while retaining the remaining pretrained parameters.

\noindent\textbf{Calibrated Pose Fusion:}
Although historical compensation provides complementary information for occluded joints, excessive correction may perturb joints already accurately estimated from the current frame. To balance pose recovery and prediction preservation, the compensated prediction $\mathbf Y_t^U$ is blended with the original estimate $\mathbf Y_t^B$:
\vskip -0.4 cm
\begin{small}
    \begin{align}
        \mathbf Y_t^{\mathrm{ViMo}}
        =
        \mathbf Y_t^B
        +\alpha\bigl(
        \mathbf Y_t^U-\mathbf Y_t^B
        \bigr),
        \label{eq:fusion}
    \end{align}
\end{small}where $\alpha\in[0,1]$ denotes the blending coefficient.
The calibrated coefficient is kept fixed during final decoder adaptation and evaluation.
Since $\alpha$ scales the difference between the compensated and reference predictions, it controls the magnitude of pose correction without changing its direction.

\subsection{Overall Method}
\label{sec:overall}

The training and inference procedures balance pose recovery under occlusion with preservation of reliable current-frame estimates, while maintaining causal temporal processing.

\noindent\textbf{Training Objective:}
During training, samples with added occlusion use the ground-truth pose as the target, $\mathbf Z_t=\mathbf Y_t^\star$, whereas clean and post-occlusion recovery samples use the original current-frame estimate, $\mathbf Z_t=\mathbf Y_t^B$.
This target assignment encourages recovery toward the ground truth when visual evidence is incomplete, while preserving the reference prediction when the current observation is reliable.
Reference supervision is also maintained during recovery, as cached features may still contain information from previously occluded observations, discouraging unnecessary corrections after visibility is restored.

Let $e_{t,j}=\|\mathbf Y_{t,j}^{U}-\mathbf Z_{t,j}\|_2$ and $e^B_{t,j}=\|\mathbf Y_{t,j}^{B}-\mathbf Z_{t,j}\|_2$ denote the compensated-prediction and reference joint errors in millimeters, respectively.
To encourage target fitting while limiting performance degradation relative to the reference, the overall objective is defined as:
\vskip -0.4cm
\begin{small}
    \begin{align}
        \mathcal L_{\mathrm{overall}}
        =
        \frac{1}{100|\mathcal B||\mathcal J|}
        \sum_{\substack{t\in\mathcal B\\j\in\mathcal J}}
        (
        \underbrace{e_{t,j}}_{\text{\footnotesize Target fitting}}
        +
        \lambda
        \underbrace{[e_{t,j}-e^B_{t,j}]_+}_{\text{\footnotesize Excess error}}
        ),
        \label{eq:loss}
    \end{align}
\end{small}where $\mathcal B$ denotes the training batch, $\mathcal J$ contains the 20 non-wrist joints, $[x]_+=\max(0,x)$, and $\lambda$ controls the weight of the excess-error penalty. The factor $1/100$ normalizes the loss magnitude for joint errors measured in millimeters.
The first term encourages the compensated prediction to match the assigned target, whereas the second penalizes increases in joint errors relative to the reference prediction.
For clean and recovery samples, $\mathbf Z_t=\mathbf Y_t^B$ yields $e^B_{t,j}=0$, reducing the per-joint loss to $(1+\lambda)e_{t,j}$ and encouraging the compensated prediction to remain close to the reference.

\noindent\textbf{Staged Optimization:}
Both stages directly optimize $\mathbf Y_t^U$ using Eq.~\eqref{eq:loss}, allowing the compensated branch to learn the assigned target independently of the fusion coefficient. Fusion then controls the correction magnitude at inference. The temporal reader is first trained within the pretrained decoding space, then jointly optimized with the last transformer block and MANO pose and shape heads of $\mathcal P_\theta$. The encoder $\mathcal E$ and reference decoder $\mathcal P_0$ remain frozen throughout training.

\input{tables/occlusion_published}

\noindent\textbf{Causal Inference:}
During inference, each frame is reconstructed using only the current observation and two preceding encoder feature maps, without accessing future frames.
After each prediction, the current encoder output replaces the oldest cached map to maintain a history of original visual features, while compensated features are excluded from the cache to prevent previous corrections from affecting subsequent retrieval.
When no historical observations are available, all historical slots are masked and only the zero-valued null token remains, yielding $\mathbf r_t=\mathbf 0$, $\boldsymbol\delta_t=\mathbf 0$, and $\widetilde{\mathbf X}_t=\mathbf X_t$. In this case, the adapted decoder $\mathcal P_\theta$ remains active, and the final prediction is obtained through pose fusion:
\begin{equation}
\begin{aligned}
\mathbf Y_t^{\mathrm{ViMo}}
=
\mathbf Y_t^B
+\alpha\bigl(
\mathcal P_\theta(\mathbf X_t)
-\mathbf Y_t^B
\bigr).
\end{aligned}
\end{equation}
Thus, without history, the adapted decoder uses current features and its output is fused with the reference.

%% file: tables/occlusion_published.tex
\begin{table*}[t]
\centering\renewcommand{\arraystretch}{1.08}\small
\setlength{\tabcolsep}{4pt}
\caption{\textbf{Quantitative comparison of 3D hand pose reconstruction methods under current-frame and persistent occlusion on DexYCB.}}
\label{tab:vimo_occlusion_published}
\begin{tabularx}{\textwidth}{@{}l*{8}{>{\raggedleft\arraybackslash}X}@{}}\toprule
&\multicolumn{4}{c}{\textbf{Current-frame occlusion}}&\multicolumn{4}{c}{\textbf{Persistent occlusion}}\\
\cmidrule(lr){2-5}\cmidrule(lr){6-9}
\textbf{Method} & MPJPE$\downarrow$ & PA$\downarrow$ & PCK$\uparrow$ & AUC$\uparrow$ & MPJPE$\downarrow$ & PA$\downarrow$ & PCK$\uparrow$ & AUC$\uparrow$\\\midrule
MobRecon~\cite{mobrecon} & $47.40$ & $10.83$ & $32.08$ & $38.14$ & $46.58$ & $11.04$ & $32.66$ & $38.64$ \\
HandOccNet~\cite{handoccnet} & $85.38$ & $14.06$ & $9.44$ & $13.99$ & $84.61$ & $14.08$ & $9.63$ & $14.29$ \\
HaMeR~\cite{hamer} & $14.94$ & $5.95$ & $79.81$ & $72.86$ & $13.72$ & $5.98$ & $81.42$ & $73.97$ \\
HandBooster + HON~\cite{handbooster} & $26.97$ & $8.22$ & $49.29$ & $53.22$ & $26.16$ & $8.42$ & $49.56$ & $53.59$ \\
Hamba~\cite{hamba} & $17.88$ & $6.40$ & $72.08$ & $67.95$ & $16.45$ & $6.46$ & $73.89$ & $69.24$ \\
WiLoR~\cite{wilor} & $17.21$ & $6.40$ & $73.68$ & $68.98$ & $16.16$ & $6.48$ & $74.89$ & $69.89$ \\
\midrule
H2ONet~\cite{h2onet} & $31.24$ & $8.02$ & $43.83$ & $49.09$ & $30.38$ & $8.30$ & $44.14$ & $49.51$ \\
Pose-Guided~\cite{poseguided} & $34.82$ & $10.15$ & $40.07$ & $45.69$ & $34.04$ & $10.15$ & $39.28$ & $45.31$ \\
\midrule
\rowcolor{paperbluebg}\textbf{ViMo (ours)} & $\mathbf{11.83}$ & $\mathbf{5.15}$ & $\mathbf{87.92}$ & $\mathbf{78.14}$ & $\mathbf{11.71}$ & $\mathbf{5.41}$ & $\mathbf{86.81}$ & $\mathbf{77.40}$ \\
\bottomrule\end{tabularx}
\end{table*}

%% file: sec/4_experiments.tex
\section{Experiments}
\label{sec:experiments}
\renewcommand{\textfraction}{0.18}
\renewcommand{\topfraction}{0.80}
\setlength{\textfloatsep}{12pt plus 2pt minus 2pt}
\setlength{\dbltextfloatsep}{12pt plus 2pt minus 2pt}
\setlength{\floatsep}{10pt plus 2pt minus 2pt}
\setlength{\dblfloatsep}{10pt plus 2pt minus 2pt}

Extensive experiments are conducted to validate the effectiveness of ViMo from multiple perspectives, including occlusion recovery, accuracy preservation, and the contributions of historical context and individual components.

\input{tables/ho3d_occlusion}

\subsection{Experimental Settings}
\label{sec:setup}

Experiments are conducted on DexYCB~\cite{dexycb} (s0) and HO3Dv3~\cite{honnotate,ho3dv3} under two occlusion settings: current-frame occlusion with unmasked history and persistent occlusion affecting both current and historical frames.
All methods use identical ground-truth bounding boxes, hand sides, and $96\times96$ occlusion masks within $256\times256$ crops.
Persistent occlusion lasts 30 consecutive frames, with evaluation restricted to masked frames, while original inputs assess accuracy preservation.
We report 21-joint MPJPE (mm), PA-MPJPE, PCK@20~mm, and AUC over 0-50~mm, with detailed protocols provided in the supplement.

\noindent\textbf{Comparative Methods:}
We compare ViMo with six image-based methods (MobRecon~\cite{mobrecon}, HandOccNet~\cite{handoccnet}, HaMeR~\cite{hamer}, HandBooster with HandOccNet~\cite{handbooster}, Hamba~\cite{hamba}, and WiLoR~\cite{wilor}) and two temporal methods (H2ONet~\cite{h2onet} and Pose-Guided~\cite{poseguided}) under common occlusion settings and metrics.
The tabulated HaMeR baseline is retrained on DexYCB, whereas ViMo's reference branch uses frozen pretrained HaMeR weights.

\noindent\textbf{Implementation Details:}
ViMo builds on pretrained HaMeR~\cite{hamer} with four attention heads and a retrieval dimension of 128. The temporal reader is trained for 4,500 updates, followed by 1,500 joint optimization updates with selected decoder layers. AdamW~\cite{adamw} is used with a batch size of 24, $\lambda=0.1$, and reader/decoder learning rates of $10^{-4}$/$10^{-5}$.
Trained on DexYCB, ViMo is directly evaluated on HO3Dv3 without any further adaptation, using the same model parameters and fusion coefficients.

\subsection{Comparison Results}
\input{figures/comparison_float_blocks}
\input{figures/historical_attention_block}

\input{figures/temporal_end}

\input{figures/population_temporal_block}

\noindent\textbf{Reconstruction under Occlusion:}
The quantitative results under current-frame and persistent occlusion are summarized in Tables~\ref{tab:vimo_occlusion_published} and~\ref{tab:ho3d_occlusion}, from which three observations can be drawn.
(1) ViMo achieves the lowest MPJPE across all four dataset--occlusion settings. On DexYCB, it reduces MPJPE by 3.12/2.00~mm over retrained HaMeR under current/persistent occlusion, with consistent improvements in PA-MPJPE, PCK, and AUC, demonstrating its effectiveness in recovering occluded hand configurations.
(2) On HO3Dv3, ViMo achieves the lowest MPJPE of 18.53/19.04~mm under current/persistent occlusion, together with the highest PCK and AUC. These results further demonstrate its effectiveness across different datasets without additional adaptation.
(3) ViMo's gains persist when both historical frames are masked, suggesting that partially observed history still provides useful context for reconstruction.

\noindent\textbf{Qualitative Comparison:}
As illustrated in Fig.~\ref{fig:qualitative}, HaMeR, Hamba, and H2ONet exhibit deviations in finger articulation and joint localization under persistent occlusion, whereas ViMo reconstructs more accurate finger configurations with lower 3D joint errors. These comparisons highlight the benefit of historical evidence in recovering occluded poses.

\input{tables/ablation_main}

\noindent\textbf{Occlusion Sensitivity:}
Fig.~\ref{fig:sensitivity} reports each method's MPJPE increase relative to its original-input error, using the same queries within each occlusion condition. ViMo shows smaller increases than HaMeR and Hamba across both datasets and occlusion settings. On DexYCB, current-frame increases are 2.52~mm for ViMo and 5.72~mm for HaMeR.

\input{figures/joint_profile_main_block}
\input{figures/mask_size_block}

\subsection{Ablation Study}
\label{sec:analysis}

To investigate the effectiveness of individual components, we conduct ablation experiments on historical inputs (H), selective aggregation (S), and decoder adaptation (D), with the results summarized in Table~\ref{tab:ablation}.
The following observations can be drawn.
\textbf{(1) Historical evidence:}
Compared with the current-repeat variant, ViMo reduces current-occlusion MPJPE by 2.31/2.38~mm on DexYCB/HO3Dv3. Repeating the current frame cannot provide additional visual evidence for occluded regions, whereas preceding observations may reveal previously visible hand configurations. The improvements therefore highlight the importance of complementary historical information for resolving occlusion ambiguity.
\textbf{(2) Selective aggregation:}
Uniform aggregation treats historical tokens equally, potentially introducing irrelevant or inconsistent visual cues. In contrast, ViMo employs current-conditioned matching to emphasize more relevant historical evidence, contributing to improved reconstruction accuracy. Since the two readers differ in parameter capacity, the comparison supports the effectiveness of the complete retrieval design rather than isolating the attention mechanism.
\textbf{(3) Decoder adaptation:}
Historical compensation already provides substantial improvements with a frozen decoder, indicating that the retrieved context contributes directly to pose reconstruction. Further adapting selected decoder layers helps accommodate the compensated features, enabling more effective integration of historical information with current spatial representations. Among the variants in Table~\ref{tab:ablation}, ViMo achieves the lowest MPJPE under both occlusion conditions on DexYCB and HO3Dv3.

\input{tables/history_interventions_main}

%% file: tables/ho3d_occlusion.tex
\begin{table*}[t]
\centering\renewcommand{\arraystretch}{1.08}\small
\setlength{\tabcolsep}{4pt}
\caption{\textbf{Quantitative comparison of 3D hand pose reconstruction methods under current-frame and persistent occlusion on HO3Dv3.}}
\label{tab:ho3d_occlusion}
\begin{tabularx}{\textwidth}{@{}l*{8}{>{\raggedleft\arraybackslash}X}@{}}\toprule
&\multicolumn{4}{c}{\textbf{Current-frame occlusion}}&\multicolumn{4}{c}{\textbf{Persistent occlusion}}\\
\cmidrule(lr){2-5}\cmidrule(lr){6-9}
\textbf{Method} & MPJPE$\downarrow$ & PA$\downarrow$ & PCK$\uparrow$ & AUC$\uparrow$ & MPJPE$\downarrow$ & PA$\downarrow$ & PCK$\uparrow$ & AUC$\uparrow$\\\midrule
MobRecon~\cite{mobrecon} & $96.01$ & $16.16$ & $8.20$ & $11.99$ & $95.58$ & $16.19$ & $8.15$ & $11.98$ \\
HandOccNet~\cite{handoccnet} & $73.74$ & $15.24$ & $10.94$ & $16.32$ & $74.66$ & $15.52$ & $10.81$ & $16.16$ \\
HaMeR~\cite{hamer} & $20.76$ & $8.29$ & $58.71$ & $60.47$ & $20.46$ & $8.32$ & $59.03$ & $60.79$ \\
HandBooster + HON~\cite{handbooster} & $68.62$ & $11.79$ & $13.51$ & $20.28$ & $69.01$ & $11.92$ & $13.09$ & $19.91$ \\
Hamba~\cite{hamba} & $21.37$ & $8.14$ & $57.37$ & $59.68$ & $21.15$ & $8.18$ & $57.11$ & $59.78$ \\
WiLoR~\cite{wilor} & $19.85$ & $7.81$ & $61.07$ & $61.90$ & $19.85$ & $\mathbf{7.84}$ & $60.85$ & $61.83$ \\
\midrule
H2ONet~\cite{h2onet} & $71.52$ & $10.99$ & $13.55$ & $20.07$ & $72.04$ & $11.14$ & $13.22$ & $19.73$ \\
Pose-Guided~\cite{poseguided} & $80.05$ & $15.96$ & $12.58$ & $18.29$ & $82.91$ & $16.36$ & $11.95$ & $17.46$ \\
\midrule
\rowcolor{paperbluebg}\textbf{ViMo (ours)} & $\mathbf{18.53}$ & $\mathbf{7.72}$ & $\mathbf{64.40}$ & $\mathbf{64.10}$ & $\mathbf{19.04}$ & $7.95$ & $\mathbf{62.68}$ & $\mathbf{63.10}$ \\
\bottomrule\end{tabularx}
\end{table*}

%% file: figures/comparison_float_blocks.tex
\input{figures/qualitative_start}
\begin{figure}[t]
\centering
\includegraphics[width=\columnwidth]{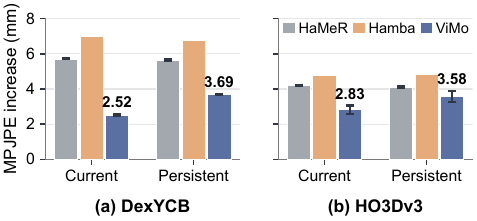}
\caption{\textbf{Occlusion-induced error on DexYCB and HO3Dv3.} MPJPE increases on matched queries versus original inputs.}
\label{fig:sensitivity}
\end{figure}

%% file: figures/qualitative_start.tex
\begin{figure*}[t]
\centering
\includegraphics[width=0.94\textwidth]{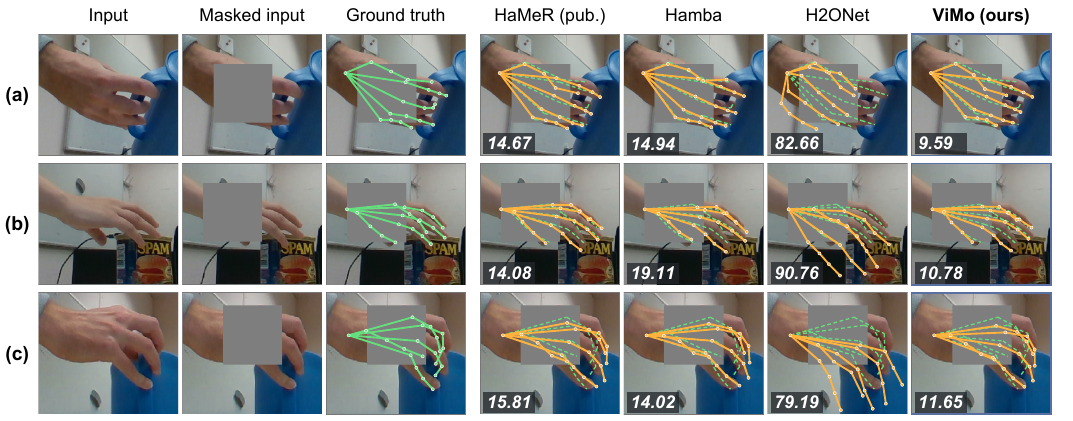}
\caption{\textbf{Qualitative comparison of 3D hand pose reconstruction} under persistent occlusion on HO3Dv3. Green and orange skeletons represent ground-truth and predicted poses, respectively, with corresponding MPJPE values reported in millimeters.}
\label{fig:qualitative}
\end{figure*}

%% file: figures/historical_attention_block.tex
\begin{figure}[t]
\centering
\includegraphics[width=\columnwidth]{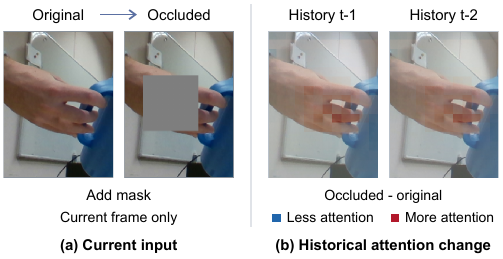}
\caption{\textbf{Current-conditioned historical attention under occlusion.} With historical frames unchanged, occluding the current frame redistributes attention across historical spatial tokens.}
\label{fig:attention_main}
\end{figure}

%% file: figures/temporal_end.tex
\begin{figure*}[t]
\centering
\includegraphics[width=\textwidth]{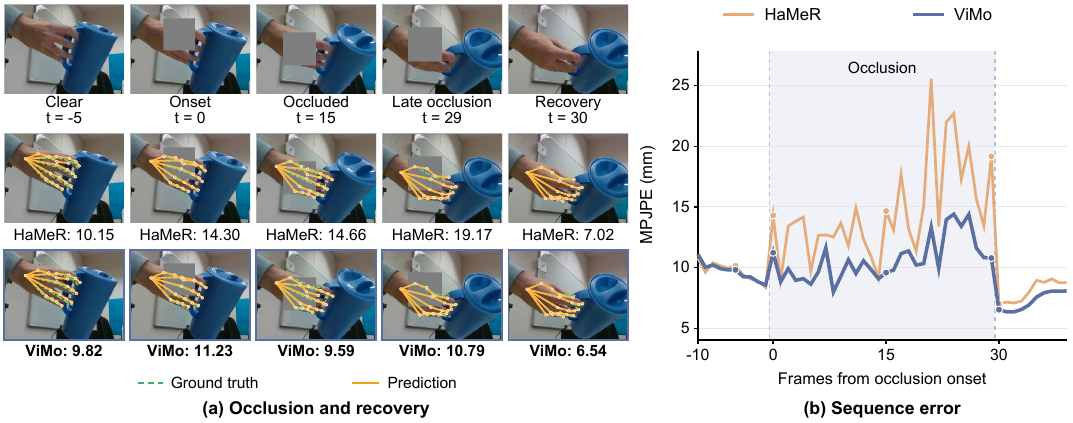}
\caption{\textbf{Hand pose reconstruction during occlusion and recovery on HO3Dv3.} Green and orange skeletons denote ground-truth and predicted poses, respectively. MPJPE is reported in millimeters.}
\label{fig:recovery}
\end{figure*}

%% file: figures/population_temporal_block.tex
\begin{figure}[t]
\centering
\includegraphics[width=\columnwidth]{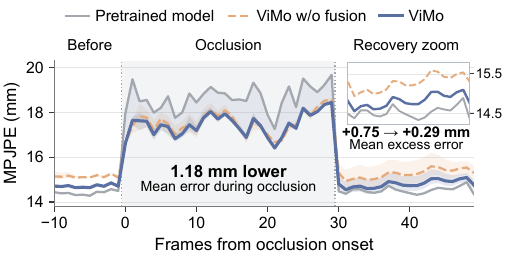}
\caption{\textbf{Occlusion and recovery on HO3Dv3.} Comparison of MPJPE trajectories between pretrained HaMeR and ViMo.}
\label{fig:population_temporal}
\end{figure}

%% file: tables/ablation_main.tex
\begin{table}[t]
\centering\scriptsize\setlength{\tabcolsep}{0.8pt}\renewcommand{\arraystretch}{1.25}
\caption{\textbf{ViMo ablation study on DexYCB and HO3Dv3.} Historical inputs, selective aggregation, and decoder adaptation.}
\label{tab:ablation}
\begin{tabular}{@{}lcccrrrr@{}}\toprule
&\multicolumn{3}{c}{Modules}&\multicolumn{2}{c}{\textbf{DexYCB}}&\multicolumn{2}{c}{\textbf{HO3Dv3}}\\
\cmidrule(lr){2-4}\cmidrule(lr){5-6}\cmidrule(l){7-8}
Model & H & S & D & Current & Persistent & Current & Persistent\\\midrule
Pretrained & -- & -- & -- & $16.04{\scriptstyle\pm0.00}$ & $14.66{\scriptstyle\pm0.00}$ & $21.10{\scriptstyle\pm0.00}$ & $20.81{\scriptstyle\pm0.00}$\\
Current repeat & -- & $\checkmark$ & $\checkmark$ & $14.14{\scriptstyle\pm0.11}$ & $12.94{\scriptstyle\pm0.13}$ & $20.91{\scriptstyle\pm0.28}$ & $20.57{\scriptstyle\pm0.30}$\\
Uniform history & $\checkmark$ & -- & $\checkmark$ & $13.70{\scriptstyle\pm0.09}$ & $12.80{\scriptstyle\pm0.06}$ & $18.63{\scriptstyle\pm0.14}$ & ${19.87}{\scriptstyle\pm0.17}$\\
Frozen decoder & $\checkmark$ & $\checkmark$ & -- & $11.84{\scriptstyle\pm0.07}$ & ${11.79}{\scriptstyle\pm0.04}$ & $18.59{\scriptstyle\pm0.17}$ & $19.09{\scriptstyle\pm0.19}$\\
\midrule
\rowcolor{paperbluebg}
\textbf{ViMo} & $\checkmark$ & $\checkmark$ & $\checkmark$ & $\mathbf{11.83}{\scriptstyle\pm0.12}$ & $\mathbf{11.71}{\scriptstyle\pm0.06}$ & $\mathbf{18.53}{\scriptstyle\pm0.17}$ & $\mathbf{19.04}{\scriptstyle\pm0.18}$\\
\bottomrule\end{tabular}
\end{table}

%% file: figures/joint_profile_main_block.tex
\begin{figure}[t]
\centering
\includegraphics[width=\columnwidth]{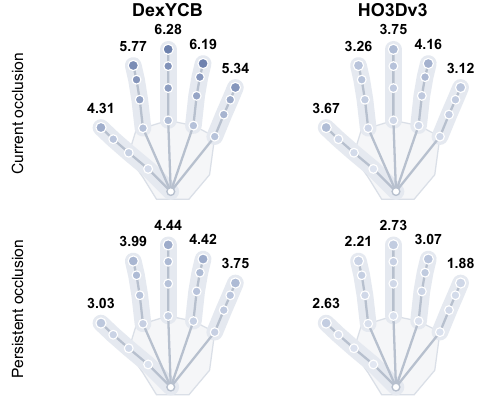}
\caption{\textbf{Joint-wise reconstruction gains on DexYCB and HO3Dv3.} MPJPE reductions relative to pretrained HaMeR, highlighting larger improvements at the fingertips.}
\label{fig:joint_profile_main}
\end{figure}

%% file: figures/mask_size_block.tex
\begin{figure}[t]
\centering
\includegraphics[width=\columnwidth]{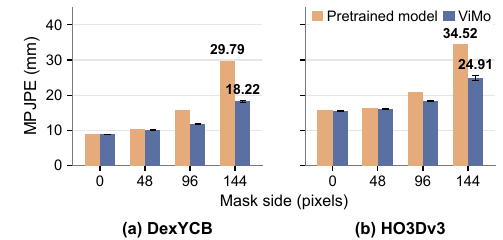}
\caption{\textbf{Sensitivity to occlusion size.} Comparison of reconstruction errors across varying mask sizes on DexYCB and HO3Dv3.}
\label{fig:mask_size}
\end{figure}

%% file: tables/history_interventions_main.tex
\begin{table}[t]
\centering\footnotesize\setlength{\tabcolsep}{2.5pt}\renewcommand{\arraystretch}{1.12}
\caption{\textbf{Impact of historical information on ViMo.} Comparison under different historical input interventions.}
\label{tab:history_interventions}
\begin{tabular}{@{}lrrrr@{}}\toprule
&\multicolumn{2}{c}{\textbf{DexYCB}}&\multicolumn{2}{c}{\textbf{HO3Dv3}}\\
\cmidrule(lr){2-3}\cmidrule(l){4-5}
History & Current & Persistent & Current & Persistent\\\midrule
\rowcolor{paperbluebg}
\textbf{Normal} & $11.83{\scriptstyle\,\pm0.12}$ & $11.71{\scriptstyle\,\pm0.06}$ & $18.53{\scriptstyle\,\pm0.17}$ & $19.04{\scriptstyle\,\pm0.18}$\\
Swap order & $11.85{\scriptstyle\,\pm0.11}$ & $11.72{\scriptstyle\,\pm0.06}$ & $18.53{\scriptstyle\,\pm0.17}$ & $19.04{\scriptstyle\,\pm0.18}$\\
Recent only & $11.82{\scriptstyle\,\pm0.12}$ & $12.02{\scriptstyle\,\pm0.06}$ & $18.53{\scriptstyle\,\pm0.17}$ & $19.26{\scriptstyle\,\pm0.19}$\\
Older only & $12.08{\scriptstyle\,\pm0.11}$ & $12.01{\scriptstyle\,\pm0.06}$ & $18.53{\scriptstyle\,\pm0.17}$ & $19.19{\scriptstyle\,\pm0.20}$\\
No history & $15.85{\scriptstyle\,\pm0.11}$ & $14.51{\scriptstyle\,\pm0.10}$ & $21.02{\scriptstyle\,\pm0.14}$ & $20.71{\scriptstyle\,\pm0.14}$\\
Unrelated & $40.28{\scriptstyle\,\pm1.44}$ & $36.24{\scriptstyle\,\pm1.51}$ & $49.30{\scriptstyle\,\pm0.55}$ & $46.48{\scriptstyle\,\pm0.27}$\\
\bottomrule\end{tabular}
\end{table}

%% file: sec/5_analysis.tex
\subsection{Analysis of Temporal Compensation}
\label{sec:visualization}

To examine temporal compensation, we analyze historical relevance, reconstruction during occlusion and recovery, and the distribution of gains across hand joints.

\noindent\textbf{Historical Evidence and Retrieval:}
Table~\ref{tab:history_interventions} evaluates different historical inputs (H). Reordering or retaining only one frame causes minor performance changes, suggesting overlapping visual evidence across adjacent frames. In contrast, removing history substantially degrades reconstruction accuracy, while unrelated observations introduce much larger errors, emphasizing the importance of historical relevance. Under current-frame occlusion, removing history raises MPJPE by 4.02~mm on DexYCB and 2.50~mm on HO3Dv3, whereas exchanging the slots changes the reported error by at most 0.02~mm. These comparisons suggest that relevant visual content contributes more than the ordering of two adjacent observations. To examine selective aggregation (S), Fig.~\ref{fig:attention_main} visualizes attention changes when the current frame is occluded while history remains unchanged. This redistribution across historical tokens shows that retrieval responds to current visual conditions through query-dependent weighting across historical frames and spatial locations.

\noindent\textbf{Occlusion and Recovery:}
Figs.~\ref{fig:recovery} and~\ref{fig:population_temporal} show sustained improvements when both cached frames are partially occluded, suggesting that the reader exploits complementary evidence from remaining visible regions. Once current visibility is restored, pose fusion reduces deviations from reliable current-frame predictions, supporting recovery while limiting residual temporal interference. During recovery, historical maps can still contain masked observations even after the current image becomes clear. Regulating the correction therefore remains useful until these observations leave the cache through subsequent memory updates.

\noindent\textbf{Spatial Distribution of Gains:}
Fig.~\ref{fig:joint_profile_main} reveals non-uniform reconstruction improvements across hand joints, with larger gains generally observed toward the fingertips. Although shared residual compensation introduces common historical context, it preserves spatial differences among current-frame tokens. The adapted decoder can therefore combine historical evidence with distinct spatial features to generate joint-specific corrections, providing a plausible explanation for the observed variation in reconstruction gains.

%% file: sec/5b_query_distribution.tex
\subsection{Sensitivity Analysis}
\label{sec:sensitivity_temporal}
\label{sec:query_distribution}

We examine ViMo's sensitivity to fusion strength and occlusion extent, focusing on the balance between historical compensation and prediction preservation.

\noindent\textbf{Fusion Strength:}
Coefficient sweeps in the supplement show that increasing $\alpha$ generally lowers occlusion error but increases the fraction of queries with a mean non-wrist error at least 2~mm above the reference. Fig.~\ref{fig:population_temporal} further shows that fusion reduces recovery-phase excess MPJPE relative to pretrained HaMeR from 0.75 to 0.29~mm. The main comparisons retain the original fusion coefficients.

\noindent\textbf{Occlusion Extent:}
Fig.~\ref{fig:mask_size} compares different mask sizes on DexYCB and HO3Dv3 with fixed mask centers and unchanged history. ViMo's gains over pretrained HaMeR increase with occlusion severity, reaching 11.57~mm on DexYCB and 9.61~mm on HO3Dv3 for $144\times144$ masks. Historical evidence thus becomes more valuable as current visual cues diminish, although absolute errors increase for both models. Further results appear in the supplement.

%% file: sec/6_conclusion.tex
\Needspace{4\baselineskip}
\section{Conclusion}
\label{sec:conclusion}

ViMo exploits historical visual evidence for causal 3D hand pose reconstruction. Current-conditioned retrieval selects spatial context, shared residual compensation preserves current token differences, and prediction fusion regulates temporal corrections. Experiments demonstrate improved reconstruction under current-frame and persistent occlusion while maintaining competitive accuracy on original inputs. Analyses show that gains depend on historical relevance and increase as current visibility decreases. Joint-level results reveal larger gains toward the fingertips, while recovery analysis supports moderating corrections after occlusion.

\noindent\textbf{Limitations:}
The effectiveness of temporal compensation depends on whether historical observations provide visual cues that supplement missing current-frame evidence while remaining relevant to the current hand configuration. Future work will study natural occlusion and efficient streaming.

%% file: sec/supplement_start.tex
\onecolumn
\pagestyle{plain}
\pdfbookmark[1]{Supplementary Material}{supplementary}
\setcounter{section}{0}
\setcounter{equation}{0}
\setcounter{figure}{0}
\setcounter{table}{0}
\renewcommand{\thesection}{S\arabic{section}}
\renewcommand{\thesubsection}{\thesection.\arabic{subsection}}
\renewcommand{\theequation}{S\arabic{equation}}
\renewcommand{\thefigure}{S\arabic{figure}}
\renewcommand{\thetable}{S\arabic{table}}
\renewcommand{\theHsection}{supp.\arabic{section}}
\renewcommand{\theHsubsection}{\theHsection.\arabic{subsection}}
\renewcommand{\theHequation}{supp.\arabic{equation}}
\renewcommand{\theHfigure}{supp.\arabic{figure}}
\renewcommand{\theHtable}{supp.\arabic{table}}
\setcounter{topnumber}{4}
\setcounter{bottomnumber}{3}
\setcounter{totalnumber}{6}
\renewcommand{\topfraction}{0.90}
\renewcommand{\bottomfraction}{0.85}
\renewcommand{\textfraction}{0.08}
\renewcommand{\floatpagefraction}{0.85}
\setlength{\floatsep}{10pt plus 2pt minus 2pt}
\setlength{\intextsep}{8pt plus 2pt minus 2pt}
\setlength{\textfloatsep}{10pt plus 2pt minus 2pt}
\captionsetup{font=small,skip=5pt}
\hfuzz=0pt
\vfuzz=0pt

\noindent{\small\bfseries ViMo: Visual-Motion Context for Causal 3D Hand Pose Reconstruction}\par
\vspace{5pt}
{\color{dstarrule}\hrule height 0.45pt}
\vspace{12pt}
\noindent{\fontsize{16}{19}\selectfont\bfseries Supplementary Material}\par
\vspace{8pt}
\noindent This supplement describes the implementation and evaluation protocols, presents additional comparisons, and examines how historical observations affect reconstruction under occlusion.

\begin{center}
\small
\begin{tabularx}{\linewidth}{@{}lXr@{}}
\toprule
Section & Contents & Page\\\midrule
\ref{sec:supp_implementation} & \hyperref[sec:supp_implementation]{Implementation and model analysis} & \pageref{sec:supp_implementation}\\
\ref{sec:supp_protocol} & \hyperref[sec:supp_protocol]{Evaluation protocol and statistical reporting} & \pageref{sec:supp_protocol}\\
\ref{sec:supp_baselines} & \hyperref[sec:supp_baselines]{Additional baseline comparisons} & \pageref{sec:supp_baselines}\\
\ref{sec:supp_controls} & \hyperref[sec:supp_controls]{Additional controls and prediction preservation} & \pageref{sec:supp_controls}\\
\ref{sec:supp_history} & \hyperref[sec:supp_history]{Historical input interventions} & \pageref{sec:supp_history}\\
\ref{sec:supp_temporal} & \hyperref[sec:supp_temporal]{Qualitative results and temporal behavior} & \pageref{sec:supp_temporal}\\
\ref{sec:supp_sensitivity} & \hyperref[sec:supp_sensitivity]{Sensitivity and joint-level analysis} & \pageref{sec:supp_sensitivity}\\
\ref{sec:supp_attention} & \hyperref[sec:supp_attention]{Attention retrieval visualizations} & \pageref{sec:supp_attention}\\
\bottomrule
\end{tabularx}
\end{center}
\input{sec/S_supplement}

\FloatBarrier

%% file: sec/S_supplement.tex
\section{Implementation and Model Analysis}
\label{sec:supp_implementation}
\noindent\textbf{Model and Reference:}
ViMo builds on pretrained HaMeR~\cite{hamer}, keeping its image encoder $\mathcal E$ and reference decoder $\mathcal P_0$ unchanged during training. The compensated decoder $\mathcal P_\theta$ starts from the same weights, with its last transformer block and pose and shape heads adapted in the final stage. This current-frame reference is labeled ``Pretrained model'' in figures and tables, and $B$ in equations. Unless stated otherwise, gains are measured against it. The quantitative HaMeR baseline uses a separately adapted decoder trained on the same 600 recordings, with BF16 cached encoder features and CPU FP32 decoding. Qualitative comparisons use released HaMeR weights.

\noindent\textbf{Sources of Pose Correction:}
Historical compensation and decoder adaptation both contribute to pose correction. Let $\mathbf X_t$ and $\widetilde{\mathbf X}_t$ denote current and compensated features, $\mathcal P_\theta$ the adapted decoder, and $\mathbf Y_t^B$ the reference. For the compensated prediction $\mathbf Y_t^U=\mathcal P_\theta(\widetilde{\mathbf X}_t)$, the correction $\mathbf C_t=\mathbf Y_t^U-\mathbf Y_t^B$ can be decomposed as
\begin{small}
    \begin{equation}
        \begin{aligned}
            \mathbf C_t^{\mathrm{hist}}
            &=\mathcal P_\theta(\widetilde{\mathbf X}_t)-\mathcal P_\theta(\mathbf X_t),\\
            \mathbf C_t^{\mathrm{dec}}
            &=\mathcal P_\theta(\mathbf X_t)-\mathbf Y_t^B,\\
            \mathbf C_t&=\mathbf C_t^{\mathrm{hist}}+\mathbf C_t^{\mathrm{dec}}.
        \end{aligned}
        \label{eq:supp_correction_sources}
    \end{equation}
\end{small}where $\mathbf C_t^{\mathrm{hist}}$ measures the effect of feature compensation through the same decoder, while $\mathbf C_t^{\mathrm{dec}}$ captures decoder adaptation on the original features. The intermediate prediction $\mathcal P_\theta(\mathbf X_t)$ is used only for this analysis. Consequently, removing history eliminates the feature contribution but does not necessarily recover the current-frame reference.

\noindent\textbf{Reader Architecture:}
The encoder produces $1280\times16\times12$ features, flattened into 192 spatial tokens. Query, key, and value projections reduce 1280 channels to 128, divided among four heads with 32 channels each. Current and historical branches use separate affine layer normalization; linear projections omit biases. Two 128-dimensional temporal embeddings, initialized with standard deviation 0.02, are added to keys only. The output projection is initialized to zero. The reader contains 660,736 trainable parameters, and the adapted decoder layers add 6,672,490, giving 7,333,226 in the final optimization stage.

The cache stores observed encoder features with their actual occlusions, excluding compensated features. Missing slots are zero-filled before normalization and masked during attention, while the zero-key, zero-value null token remains available. Without history, compensation is zero, but the adapted decoder can still differ from the reference. Availability masks indicate missing observations without verifying physical-hand association.

\noindent\textbf{Training Schedule:}
Reader training comprises 3,000 updates followed by 1,500 with a newly initialized AdamW optimizer. The final 1,500 jointly optimize the reader and selected decoder layers, retaining the reader's optimizer moments and random state while initializing the decoder optimizer without accumulated moments. Reader and decoder learning rates are $10^{-4}$ and $10^{-5}$, with weight decay $10^{-4}$ and separate gradient-norm clipping at 5. Microbatches of two yield an effective batch size of 24. Parameters and features use FP32, forward computation uses BF16, and fusion uses FP64, with TF32 disabled.

Evaluation is conducted across three random seeds using the checkpoints obtained after 6,000 updates. The current-repeat and history-query controls follow the same initialization and training settings, including the 600-recording coverage and within-seed sample order. Full ViMo uses the predictions from the corresponding final runs.

\noindent\textbf{Supervision and Fusion:}
Damaged queries use ground-truth 3D joints, while clean and recovery queries use the current-frame reference. The objective averages $e+0.1[e-e^B]_+$ over the 20 non-wrist joints and the full batch, preserving the sampled proportions, then divides millimeter distances by 100. For preservation queries, $e^B=0$ reduces the contribution to $1.1e/100$. The compensated prediction is supervised directly, before fusion, without a PA loss.

Fusion coefficients are inherited from the earlier calibration: 0.670281 for run 1 and 0.7 for runs 2 and 3. Calibration minimized the mean non-wrist joint error (RR20) on damaged inputs subject to mean-error constraints on preservation windows, followed by the prescribed attenuation. These constraints apply to the calibration stage and do not guarantee preservation for every query after decoder adaptation. The coefficients are retained throughout final adaptation and evaluation, including original, masked, and recovery inputs on both datasets.

\subsection{Computational Cost}
For $N=192$, $C=1280$, and $d=128$, the reader's projection and attention operations require
\begin{equation}
 NCd+2NC(2d)+dC+2(2N+1)d,
\end{equation}
yielding 157.55 million multiply--accumulate operations for the query, key, value, and output projections and attention products. This count excludes normalization, softmax, averaging, memory transfer, encoding, decoding, and MANO. The two-map cache stores $2NC$ values per track, excluding auxiliary buffers. Since inference also requires both reference and compensated decoding, the reader cost alone does not establish end-to-end efficiency; streaming latency has not been measured.

\FloatBarrier
\Needspace{8\baselineskip}
\section{Evaluation Protocol and Statistical Reporting}
\label{sec:supp_protocol}
\noindent\textbf{Baseline Sources and Training:}
HaMeR~\cite{hamer} and MobRecon~\cite{mobrecon} are trained on the same 600 DexYCB recordings as ViMo, with three runs each. HaMeR adapts selected decoder layers for 1,500 updates per run, whereas MobRecon is trained for 38 epochs (128,250 updates). The remaining six baselines, including Hamba~\cite{hamba} and WiLoR~\cite{wilor}, each use one public checkpoint. HandBooster + HON denotes HandBooster~\cite{handbooster} with HandOccNet. All methods receive identical ground-truth boxes, hand sides, and image masks while retaining their native preprocessing. Temporal methods additionally receive the available preceding observations. These comparisons therefore assess complete systems under common inputs, with differences in training sources and budgets.

ViMo's reader training and decoder adaptation use only DexYCB. The same checkpoints and fusion coefficients are evaluated on HO3Dv3 without further adaptation. Since released HaMeR pretraining already includes HO3D, this distinction applies specifically to the ViMo training stages.

Pose-Guided~\cite{poseguided} additionally uses ground-truth root depth and camera intrinsics, and its public training code selects checkpoints on s0 test data. HandOccNet~\cite{handoccnet} uses author-associated HandNeRF demonstration weights whose training data could not be verified. The data used for H2ONet~\cite{h2onet}'s checkpoint selection are also unverified. All eight baselines and ViMo are evaluated on both datasets using their native joint definitions.

\noindent\textbf{Evaluation Conditions:}
DexYCB~\cite{dexycb} s0 comprises 160 recordings, eight participants, eight views, and 78,768 queries. HO3Dv3~\cite{honnotate,ho3dv3} contains 20,137 queries from 13 camera sequences and four physical captures. Original inputs and current-frame occlusion use all queries; the latter masks only the current image. Persistent occlusion masks 30 consecutive frames after a 20-frame warm-up in each 80-frame cycle, with cached features retaining their observed occlusions. Scores use only the 38,208 damaged DexYCB queries and 7,550 damaged HO3Dv3 queries. Original-input comparisons use these same queries without added masks; recovery and unmasked frames are evaluated separately.

\noindent\textbf{Mask Geometry:}
The $96\times96$ mask is defined in a $256\times256$ reference crop. Its position is deterministic from the frame address. The crop is centered at the supplied box with square extent $4/3$ of the larger box side; horizontal mask coordinates are mirrored for left hands. Rectangle corners are mapped to the physical $640\times480$ image, rounded outward, and clipped. The same pixels are filled with value 127 before each method's native crop, flip, and resize.

\noindent\textbf{Metrics:}
MPJPE and PA-MPJPE are reported in millimeters. Native MPJPE averages all 21 joint distances without PA. DexYCB predictions are wrist-aligned, while HO3Dv3 retains its native evaluation coordinates. External-system comparisons use proper-rotation PA on DexYCB and official reflection-permitting PA on HO3Dv3 with its meter-unit convention. Final-model controls and historical interventions retain reflection-permitting official PA on both datasets, as specified in Section~\ref{sec:supp_history_diagnostics}. PCK reports the percentage of joint errors at most 20~mm; AUC integrates the jointwise PCK curve over 0--50~mm and is also expressed in percent.

For query $t$, $E_t^{20}(R)$ denotes mean ground-truth error over the 20 non-wrist joints of method $R$. Deterioration is defined as
\begin{equation}
 \operatorname{Harm}_{\geq2}(R)=\frac{100}{n}\sum_{t=1}^{n}
 \mathbf 1\{E_t^{20}(R)-E_t^{20}(B)\geq2\ \mathrm{mm}\}.
\end{equation}
This rate measures substantial adverse changes relative to the pretrained model. It uses non-wrist joints, whereas the main means and distributions use the 21-joint metric; all applicable queries contribute to the denominator.

\noindent\textbf{Aggregation and Uncertainty:}
ViMo, HaMeR, and MobRecon report means over three training runs in the main tables; Table~\ref{tab:native_seed_variation} retains their means and sample standard deviations. Each remaining baseline contributes one fixed public-checkpoint result, without a baseline seed SD. The same ViMo runs are used for the main comparisons, matched module controls, and diagnostics. Predictions are scored separately before aggregation and are not ensembled. Displayed measurements use two decimal places; an SD rounded to 0.00 need not be exactly zero.

Within-seed comparisons use 2,000 paired bootstrap draws over the 160 physical DexYCB recordings. HO3Dv3 enumerates the $4^4=256$ ordered capture-resampling draws. With only four independent captures, the resulting capture intervals are descriptive and remain distinct from cross-seed SD. The unit of independence is the physical capture, \mbox{rather than individual frames or views}.

\noindent\textbf{Evaluation Scope:}
The test sets were inspected during earlier development, before the three reported training seeds were selected. Across-seed variation therefore characterizes these selected runs and should not be interpreted as an independent confirmatory evaluation. The supplementary comparisons retain the same runs and fusion coefficients without further selection.

\noindent\textbf{Data Sources:}
All reported evaluations and visualizations use the existing DexYCB and HO3D datasets. Original inputs retain their naturally occurring occlusions; controlled masks are applied in addition to these.

\FloatBarrier
\Needspace{8\baselineskip}
\section{Additional Baseline Comparisons}
\label{sec:supp_baselines}
\noindent\textbf{Original-Input Accuracy:}
Table~\ref{tab:original_comparison} compares reconstruction accuracy without added masks. ViMo achieves MPJPE of 9.31~mm on DexYCB and 15.70~mm on HO3Dv3, differing from the respective leading baselines by 0.08~mm and 0.05~mm. On DexYCB, ViMo obtains the lowest PA-MPJPE and highest AUC, while retrained HaMeR leads in MPJPE and PCK. On HO3Dv3, WiLoR leads all four metrics, including PA-MPJPE of 6.47~mm compared with ViMo's 6.80~mm. These results indicate competitive original-input accuracy, with larger gains from historical compensation under controlled occlusion.

\input{tables/supp_original_comparison}

\noindent\textbf{Paired Gains under Occlusion:}
Table~\ref{tab:baseline_paired} compares ViMo with each baseline on identical queries. Relative to retrained HaMeR, ViMo reduces error on 79.24\%/72.09\% of DexYCB queries under current-frame/persistent occlusion. Corresponding HO3Dv3 proportions are 72.53\%/66.05\%, averaged across runs. Paired means include every query, including increased errors, and all values are finite. HaMeR and MobRecon use matching training seeds; other baselines use one public checkpoint across the three ViMo runs, so their paired standard deviations reflect ViMo variation. Gains are more consistent under occlusion, while original-input differences remain mixed.

\input{tables/supp_baseline_paired}

\noindent\textbf{Across-Seed Variation:}
Table~\ref{tab:native_seed_variation} reports native-joint means and sample standard deviations for the three methods with repeated training, complementing the mean results presented in the main paper.
\input{tables/supp_native_seeds}

\Needspace{8\baselineskip}
\section{Additional Controls and Prediction Preservation}
\label{sec:supp_controls}
To examine historical evidence, query construction, and prediction fusion, Table~\ref{tab:components} presents additional controls with both MPJPE and deterioration rate. These measures describe average reconstruction accuracy and adverse changes relative to the current-frame reference, respectively. Trained variants report means and sample standard deviations across three seeds, separately from uncertainty across recordings.

\input{tables/components_final}

\noindent\textbf{Historical Evidence:}
The current-repeat control places the current representation in each available history slot during training and evaluation. It retains ViMo's reader architecture, initialization, sample order, loss, optimizer settings, decoder adaptation, fusion coefficient, and availability mask. This comparison isolates the contribution of historical observations while matching trainable capacity and training exposure. ViMo reduces MPJPE by 2.31/1.23~mm on DexYCB and 2.38/1.53~mm on HO3Dv3 under current-frame/persistent occlusion. Improvements hold across all three seeds in the four settings, supporting the value of complementary historical evidence. Differences on original inputs are smaller, with mixed directions across seeds on DexYCB.

\noindent\textbf{Query Source:}
The history-query variant derives its query by averaging normalized and projected historical features over spatial locations and then over available slots. It retains all 660,736 reader parameters and the same training and fusion settings. ViMo achieves lower error under both DexYCB occlusion conditions, whereas the history-query variant performs better on HO3Dv3. Under current-frame/persistent occlusion on HO3Dv3, this variant lowers MPJPE by 0.23/0.88~mm but increases deterioration by 2.35/1.29 percentage points, with consistent directions across all three seeds. Current conditioning thus affects the balance between mean accuracy and prediction preservation, without improving both measures across all settings.

\noindent\textbf{Prediction Fusion:}
The no-fusion control uses the same trained model with $\alpha=1$. Removing fusion lowers mean error under occlusion but increases deterioration in every evaluated condition and worsens mean error on original inputs. On HO3Dv3, lower native error can also coincide with higher PA error. These results clarify the role of fusion: it moderates the correction magnitude to improve prediction preservation, with some loss of average occlusion recovery.

\FloatBarrier
\Needspace{8\baselineskip}
\section{Historical Input Interventions}
\label{sec:supp_history}
\input{sec/S_history_diagnostics}

\FloatBarrier
\Needspace{8\baselineskip}
\section{Qualitative Results and Temporal Behavior}
\label{sec:supp_temporal}
\noindent\textbf{Qualitative Comparison:}
Qualitative comparisons use public HaMeR, Hamba, and H2ONet predictions, with HaMeR distinct from the retrained quantitative baseline. Examples are selected from ten existing 50-frame HO3Dv3 clips. At offset $+15$, eligible cases have lower run-1 MPJPE than the pretrained reference and all three comparison methods. The first three eligible frame addresses in lexicographic order are AP10/0115, MPM10/0035, and AP10/0435. These outcome-selected examples illustrate successful compensation, while aggregate metrics and deterioration rates assess performance across all queries.

\noindent\textbf{Occlusion Sensitivity:}
Occlusion sensitivity measures the MPJPE increase from original to masked inputs on identical queries, using the damaged-window subset for persistent occlusion. HaMeR and ViMo report means and sample standard deviations of three within-seed differences; Hamba uses one public checkpoint without a seed deviation. These deviations describe training variation, rather than confidence intervals across recordings. Since current-frame and persistent occlusion use different query sets, their difference does not isolate historical occlusion alone.

\begin{figure}[H]
\centering
\begin{minipage}[t]{0.47\linewidth}
\vspace{0pt}
\centering
\includegraphics[width=\linewidth]{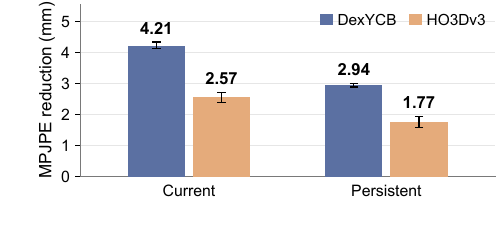}
\caption{\textbf{Gains under occlusion.} Mean reductions from the pretrained model over all queries (mm); whiskers span three seeds.}
\label{fig:gain_distribution}
\vspace{10pt}

\includegraphics[width=\linewidth]{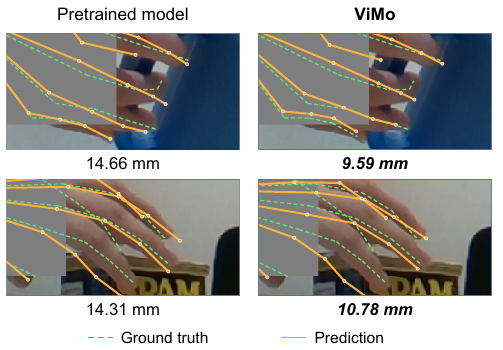}
\caption{\textbf{Local pose compensation.} Each AP10 (top) and MPM10 (bottom) example uses a shared crop and ground truth. Labels report full-hand MPJPE (mm).}
\label{fig:supp_local_compensation}
\end{minipage}\hfill
\begin{minipage}[t]{0.48\linewidth}
\vspace{0pt}
\centering
\includegraphics[width=\linewidth]{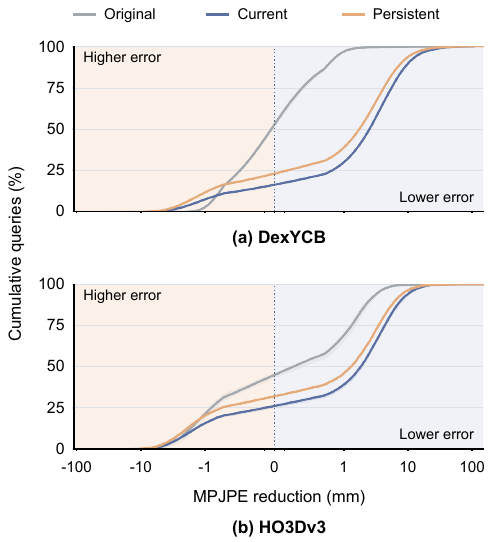}
    \caption{\textbf{Per-query gain distributions.} Mean cumulative distributions over three seeds, with their range shaded. Positive $\Delta E$ favors ViMo; all queries are included.}
    \label{fig:supp_gain_cdf}
\end{minipage}
\end{figure}

\noindent\textbf{Display Settings:}
Within each example, all methods use the same RGB image, mask, display region, root translation, and camera intrinsics. Joint skeletons are projected without PA alignment, and labels report full-hand 3D error. The enlarged views in Fig.~\ref{fig:supp_local_compensation} compare the pretrained model and ViMo in the selected AP10/0115 and MPM10/0035 regions. The original predictions and complete set of source cases are retained separately.

\noindent\textbf{Per-Query Error Changes:}
Per-query gain is $\Delta E_t=E_t^{21}(B)-E_t^{21}(\mathrm{ViMo})$ without PA. Fig.~\ref{fig:gain_distribution} reports mean MPJPE reductions, with whiskers spanning the three seed-specific means. All queries contribute, including increased errors. The positive-gain fraction counts any reduction and is averaged across seeds, describing its frequency without implying magnitude or statistical significance. No tolerance band or RR20 threshold is applied. Original inputs and current-frame occlusion use all queries; persistent occlusion uses damaged queries. Fig.~\ref{fig:supp_gain_cdf} shows the pointwise mean and seed range of complete cumulative distributions. Its symmetric-log axis is linear within $\pm0.50$~mm and retains the full distribution. Predictions are evaluated separately, and shaded ranges are descriptive rather than confidence intervals.

\begin{figure}[H]
    \centering
    \includegraphics[width=0.90\linewidth]{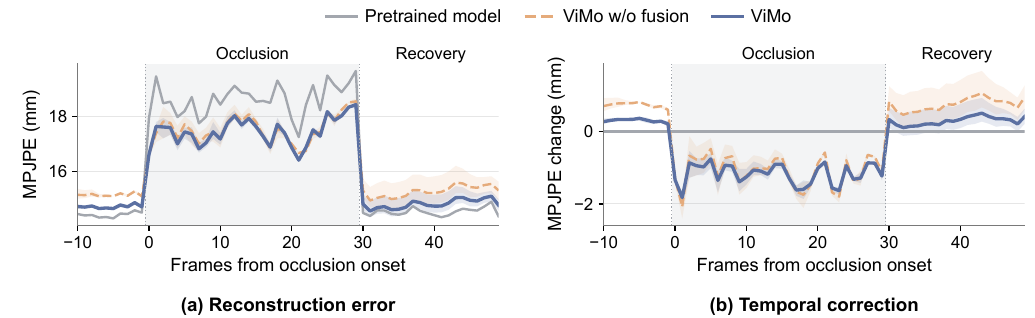}
    \caption{\textbf{Temporal behavior across HO3Dv3 captures.} Error trajectories and differences from the pretrained model, with equal weighting across captures. Shading indicates the range over three seeds. All occlusion events contribute; AP10 is only illustrative.}
    \label{fig:supp_temporal_population}
\end{figure}

\noindent\textbf{Temporal Error Curves:}
The qualitative temporal example in the main paper uses AP10 from run 1, showing offsets $-5,0,15,29,30$ within a common display region. Its 50-frame curve describes this selected window. To examine behavior across sequences, the population analysis first averages within each of the four physical captures and then across three seeds, shading their range. Frames 0--29 are masked. Fig.~\ref{fig:supp_temporal_population} presents these error trajectories and their differences from the same pretrained-model trajectory within each seed. The main-paper phase summaries average offsets 0--29 for occlusion and 30--49 for recovery, preserving equal weighting across captures in both phases.

\Needspace{6\baselineskip}
\section{Sensitivity and Joint-Level Analysis}
\label{sec:supp_sensitivity}
\begin{figure}[H]
\centering
\begin{minipage}[t]{0.48\linewidth}
\vspace{0pt}
\centering
\includegraphics[width=\linewidth]{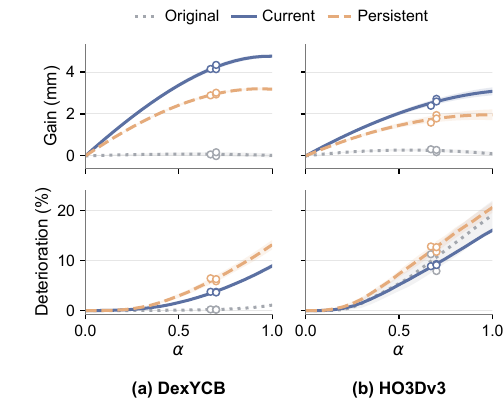}
\caption{\textbf{Sensitivity to fusion strength.} Mean $\pm$ sample SD over three seeds; circles mark the inherited coefficients.}
\label{fig:supp_alpha_sensitivity}
\end{minipage}\hfill
\begin{minipage}[t]{0.45\linewidth}
\vspace{0pt}
\centering
\includegraphics[width=\linewidth]{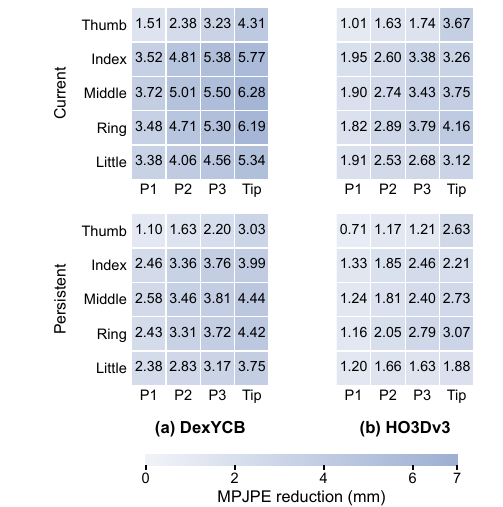}
\caption{\textbf{Joint-level gains under occlusion.} Mean per-joint error reductions from the pretrained model over three seeds (mm), with a common color scale. Each row follows a finger from P1 to its tip.}
\label{fig:supp_joint_detail}
\end{minipage}
\end{figure}

\noindent\textbf{Fusion Strength:}
To examine fusion strength, the final models are evaluated across coefficients without updating their weights. Original inputs and current-frame occlusion use all queries, while persistent occlusion uses the same damaged subset. Predictions are computed as $B+\alpha(U-B)$ in FP64 for $\alpha\in\{0,0.05,\ldots,1\}$ and the inherited seed-specific coefficients, with errors recomputed from the resulting coordinates. The inherited coefficients reproduce the final reported coordinates and errors. Fig.~\ref{fig:supp_alpha_sensitivity} shows all six dataset--condition curves with sample standard deviations. These sweeps characterize sensitivity without recalibrating the model or establishing an optimal $\alpha$.

\noindent\textbf{Joint-Level Summaries:}
Per-joint gain measures the error reduction from the pretrained model without PA. Query means are computed within each run before averaging across the three seeds, with HO3Dv3 joints following the official anatomical mapping. Fig.~\ref{fig:supp_joint_detail} reports gains from P1 to the fingertip, with zero wrist gains. The hand diagrams in the main paper visualize these per-joint mean gains, with numerical labels reporting the reduction at each fingertip.

After averaging the five fingers, gains increase toward the fingertips under both occlusion conditions. On DexYCB with current-frame occlusion, they rise from 3.12~mm at proximal joints to 5.58~mm at fingertips. Although the historical residual is shared, the decoder combines it with distinct current spatial features, allowing corrections to vary across joints. Changes on original inputs are smaller and can be negative at individual joints, with aggregate results reported in Tables~\ref{tab:original_comparison} and~\ref{tab:native_seed_variation}.

\input{sec/S_mask_size}

\Needspace{6\baselineskip}
\section{Attention Retrieval Visualizations}
\label{sec:supp_attention}
\begin{figure}[H]
\centering
\begin{minipage}[t]{0.55\linewidth}
\vspace{0pt}
\centering
\includegraphics[width=\linewidth]{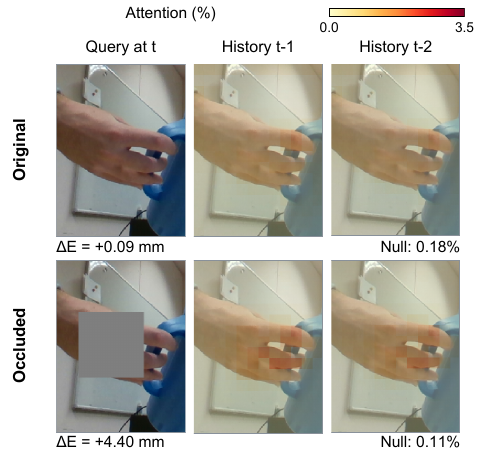}
\caption{\textbf{Current-conditioned historical retrieval.} Original and masked inputs query the same history. Colors average four attention heads; positive $\Delta E$ favors ViMo over the pretrained model.}
\label{fig:attention}
\end{minipage}\hfill
\begin{minipage}[t]{0.41\linewidth}
\vspace{0pt}
\raggedright
\noindent\textbf{Selection and Interpretation:}
Fig.~\ref{fig:attention_atlas_run1} shows AP10/0115 and MPM10/0035 from run 1, selected for positive gains under both occlusion conditions across all three runs. They illustrate successful retrieval without establishing its prevalence. The current-frame occlusion pair in Fig.~\ref{fig:attention} uses identical history, whereas persistent occlusion also masks historical inputs.

For AP10/0115 from run 1, the main-paper map shows mean attention differences between occluded and original queries over identical history, without smoothing. Red and blue denote increases and decreases on a shared $[-1.6,1.6]$ percentage-point scale, with corresponding MPJPE reductions of 0.09/4.40~mm. These maps describe the allocation of historical attention; they do not establish calibrated reliability, joint correspondence, or a causal explanation of the error reduction.
\end{minipage}
\end{figure}

To examine how current observations guide retrieval, Fig.~\ref{fig:attention} compares attention under original and masked inputs with identical historical features. The redistribution of weights illustrates the response to changes in current visual evidence. These maps use run 1, while quantitative results summarize all three training seeds.

\noindent\textbf{Attention Maps:}
The final readers process saved encoder features from clean and damaged inputs. Each of four heads uses one query to attend to 192 tokens per historical frame and the null token. Weights are averaged over heads, reshaped to $16\times12$ grids, and overlaid without smoothing on the corresponding $256\times192$ crops. A common linear color scale is used across cases, conditions, and seeds. Historical weights retain their normalization; null attention is reported separately.

CPU BF16 inference on cached FP32 features reproduces the reader's CPU output without assuming identical CUDA rounding. Displayed errors use saved predictions; encoding, decoding, training, and fusion calibration are not repeated.

\begin{figure}[H]
\centering
\includegraphics[width=0.82\linewidth]{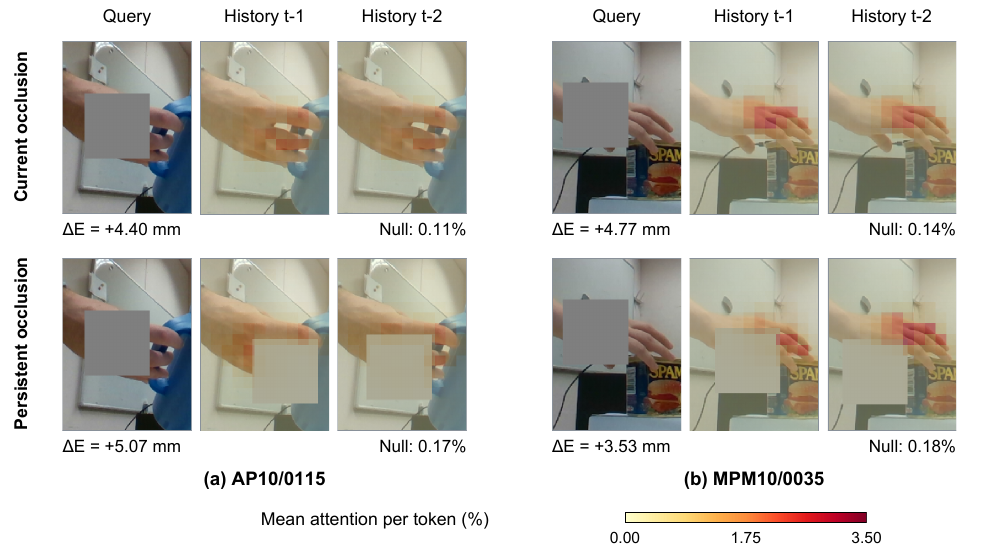}
\caption{\textbf{Historical retrieval, run 1.} The same two selected successful cases under current-frame and persistent occlusion, with a shared attention scale. Positive $\Delta E$ favors ViMo over the pretrained model.}
\label{fig:attention_atlas_run1}
\end{figure}

%% file: tables/supp_original_comparison.tex
\begin{table}[htbp]
\centering\small\renewcommand{\arraystretch}{1.08}\setlength{\tabcolsep}{4pt}
\caption{\textbf{Accuracy on original inputs.}}
\label{tab:original_comparison}
\begin{tabularx}{\textwidth}{@{}l*{8}{>{\raggedleft\arraybackslash}X}@{}}\toprule
&\multicolumn{4}{c}{\textbf{DexYCB}}&\multicolumn{4}{c}{\textbf{HO3Dv3}}\\
\cmidrule(lr){2-5}\cmidrule(lr){6-9}
\textbf{Method} & MPJPE$\downarrow$ & PA$\downarrow$ & PCK$\uparrow$ & AUC$\uparrow$ & MPJPE$\downarrow$ & PA$\downarrow$ & PCK$\uparrow$ & AUC$\uparrow$\\\midrule
MobRecon & $37.79$ & $9.76$ & $44.03$ & $47.64$ & $93.20$ & $16.40$ & $8.77$ & $12.73$ \\
HandOccNet & $47.85$ & $11.47$ & $21.83$ & $30.70$ & $55.46$ & $13.63$ & $15.63$ & $23.68$ \\
HaMeR & $\mathbf{9.23}$ & $4.36$ & $\mathbf{93.56}$ & $83.06$ & $16.56$ & $6.99$ & $70.43$ & $67.63$ \\
HandBooster + HON & $12.59$ & $5.37$ & $85.82$ & $76.36$ & $47.29$ & $9.70$ & $20.34$ & $29.80$ \\
Hamba & $10.87$ & $4.78$ & $90.39$ & $80.15$ & $16.57$ & $6.75$ & $71.10$ & $67.85$ \\
WiLoR & $11.73$ & $4.93$ & $89.51$ & $79.40$ & $\mathbf{15.65}$ & $\mathbf{6.47}$ & $\mathbf{73.97}$ & $\mathbf{69.33}$ \\
\midrule
H2ONet & $13.69$ & $5.30$ & $83.19$ & $74.75$ & $47.34$ & $9.39$ & $21.30$ & $30.87$ \\
Pose-Guided & $14.35$ & $5.95$ & $82.58$ & $74.26$ & $61.19$ & $14.07$ & $19.14$ & $26.34$ \\
\midrule
\rowcolor{paperbluebg}\textbf{ViMo (ours)} & $9.31$ & $\mathbf{4.35}$ & $93.39$ & $\mathbf{83.27}$ & $15.70$ & $6.80$ & $73.25$ & $69.26$ \\
\bottomrule\end{tabularx}
\end{table}

%% file: tables/supp_baseline_paired.tex
\begin{table}[htbp]
\centering\small\setlength{\tabcolsep}{6pt}
\caption{\textbf{Paired MPJPE reductions over baselines.} Baseline minus ViMo (mm); positive values favor ViMo.}
\label{tab:baseline_paired}
\begin{adjustbox}{max width=\linewidth}
\begin{tabular}{lrrrrrr}\toprule
&\multicolumn{3}{c}{DexYCB}&\multicolumn{3}{c}{HO3Dv3}\\
\cmidrule(lr){2-4}\cmidrule(lr){5-7}
Baseline & Original & Current & Persistent & Original & Current & Persistent\\\midrule
MobRecon & $28.49{\scriptstyle\,\pm1.90}$ & $35.57{\scriptstyle\,\pm1.14}$ & $34.87{\scriptstyle\,\pm1.01}$ & $77.49{\scriptstyle\,\pm3.86}$ & $77.48{\scriptstyle\,\pm5.13}$ & $76.54{\scriptstyle\,\pm5.38}$ \\
HandOccNet & $38.54{\scriptstyle\,\pm0.09}$ & $73.55{\scriptstyle\,\pm0.12}$ & $72.90{\scriptstyle\,\pm0.06}$ & $39.76{\scriptstyle\,\pm0.07}$ & $55.22{\scriptstyle\,\pm0.17}$ & $55.62{\scriptstyle\,\pm0.18}$ \\
HaMeR & $-0.08{\scriptstyle\,\pm0.08}$ & $3.12{\scriptstyle\,\pm0.13}$ & $2.00{\scriptstyle\,\pm0.07}$ & $0.86{\scriptstyle\,\pm0.13}$ & $2.23{\scriptstyle\,\pm0.32}$ & $1.42{\scriptstyle\,\pm0.34}$ \\
HandBooster + HON & $3.28{\scriptstyle\,\pm0.09}$ & $15.15{\scriptstyle\,\pm0.12}$ & $14.44{\scriptstyle\,\pm0.06}$ & $31.59{\scriptstyle\,\pm0.07}$ & $50.09{\scriptstyle\,\pm0.17}$ & $49.96{\scriptstyle\,\pm0.18}$ \\
Hamba & $1.56{\scriptstyle\,\pm0.09}$ & $6.05{\scriptstyle\,\pm0.12}$ & $4.74{\scriptstyle\,\pm0.06}$ & $0.87{\scriptstyle\,\pm0.07}$ & $2.84{\scriptstyle\,\pm0.17}$ & $2.11{\scriptstyle\,\pm0.18}$ \\
WiLoR & $2.42{\scriptstyle\,\pm0.09}$ & $5.38{\scriptstyle\,\pm0.12}$ & $4.44{\scriptstyle\,\pm0.06}$ & $-0.05{\scriptstyle\,\pm0.07}$ & $1.32{\scriptstyle\,\pm0.17}$ & $0.81{\scriptstyle\,\pm0.18}$ \\
H2ONet & $4.38{\scriptstyle\,\pm0.09}$ & $19.41{\scriptstyle\,\pm0.12}$ & $18.67{\scriptstyle\,\pm0.06}$ & $31.64{\scriptstyle\,\pm0.07}$ & $53.00{\scriptstyle\,\pm0.17}$ & $53.00{\scriptstyle\,\pm0.18}$ \\
Pose-Guided & $5.05{\scriptstyle\,\pm0.09}$ & $22.99{\scriptstyle\,\pm0.12}$ & $22.32{\scriptstyle\,\pm0.06}$ & $45.49{\scriptstyle\,\pm0.07}$ & $61.53{\scriptstyle\,\pm0.17}$ & $63.87{\scriptstyle\,\pm0.18}$ \\
\bottomrule\end{tabular}
\end{adjustbox}
\end{table}

%% file: tables/supp_native_seeds.tex
\begin{table}[htbp]
\centering\small\renewcommand{\arraystretch}{1.08}
\setlength{\tabcolsep}{4pt}
\caption{\textbf{Variation across training seeds.} Native-joint mean $\pm$ sample SD over three runs.}
\label{tab:native_seed_variation}
\begin{tabularx}{\textwidth}{@{}ll*{4}{>{\raggedleft\arraybackslash}X}@{}}\toprule
\textbf{Method} & Condition & MPJPE$\downarrow$ & PA$\downarrow$ & PCK$\uparrow$ & AUC$\uparrow$\\\midrule
\multicolumn{6}{l}{\textbf{DexYCB}}\\
MobRecon & Original & $37.79{\scriptstyle\,\pm1.82}$ & $9.76{\scriptstyle\,\pm0.25}$ & $44.03{\scriptstyle\,\pm2.25}$ & $47.64{\scriptstyle\,\pm1.79}$ \\
 & Current & $47.40{\scriptstyle\,\pm1.05}$ & $10.83{\scriptstyle\,\pm0.10}$ & $32.08{\scriptstyle\,\pm0.92}$ & $38.14{\scriptstyle\,\pm0.84}$ \\
 & Persistent & $46.58{\scriptstyle\,\pm0.97}$ & $11.04{\scriptstyle\,\pm0.13}$ & $32.66{\scriptstyle\,\pm0.87}$ & $38.64{\scriptstyle\,\pm0.81}$ \\
HaMeR & Original & $9.23{\scriptstyle\,\pm0.01}$ & $4.36{\scriptstyle\,\pm0.01}$ & $93.56{\scriptstyle\,\pm0.05}$ & $83.06{\scriptstyle\,\pm0.07}$ \\
 & Current & $14.94{\scriptstyle\,\pm0.02}$ & $5.95{\scriptstyle\,\pm0.00}$ & $79.81{\scriptstyle\,\pm0.05}$ & $72.86{\scriptstyle\,\pm0.03}$ \\
 & Persistent & $13.72{\scriptstyle\,\pm0.02}$ & $5.98{\scriptstyle\,\pm0.01}$ & $81.42{\scriptstyle\,\pm0.04}$ & $73.97{\scriptstyle\,\pm0.04}$ \\
\rowcolor{paperbluebg}\textbf{ViMo (ours)} & Original & $9.31{\scriptstyle\,\pm0.09}$ & $4.35{\scriptstyle\,\pm0.02}$ & $93.39{\scriptstyle\,\pm0.04}$ & $83.27{\scriptstyle\,\pm0.05}$ \\
\rowcolor{paperbluebg} & Current & $11.83{\scriptstyle\,\pm0.12}$ & $5.15{\scriptstyle\,\pm0.04}$ & $87.92{\scriptstyle\,\pm0.23}$ & $78.14{\scriptstyle\,\pm0.15}$ \\
\rowcolor{paperbluebg} & Persistent & $11.71{\scriptstyle\,\pm0.06}$ & $5.41{\scriptstyle\,\pm0.03}$ & $86.81{\scriptstyle\,\pm0.14}$ & $77.40{\scriptstyle\,\pm0.08}$ \\
\midrule
\multicolumn{6}{l}{\textbf{HO3Dv3}}\\
MobRecon & Original & $93.20{\scriptstyle\,\pm3.84}$ & $16.40{\scriptstyle\,\pm0.45}$ & $8.77{\scriptstyle\,\pm0.82}$ & $12.73{\scriptstyle\,\pm1.01}$ \\
 & Current & $96.01{\scriptstyle\,\pm5.07}$ & $16.16{\scriptstyle\,\pm0.30}$ & $8.20{\scriptstyle\,\pm0.65}$ & $11.99{\scriptstyle\,\pm1.02}$ \\
 & Persistent & $95.58{\scriptstyle\,\pm5.32}$ & $16.19{\scriptstyle\,\pm0.30}$ & $8.15{\scriptstyle\,\pm0.64}$ & $11.98{\scriptstyle\,\pm1.01}$ \\
HaMeR & Original & $16.56{\scriptstyle\,\pm0.17}$ & $6.99{\scriptstyle\,\pm0.02}$ & $70.43{\scriptstyle\,\pm0.59}$ & $67.63{\scriptstyle\,\pm0.33}$ \\
 & Current & $20.76{\scriptstyle\,\pm0.16}$ & $8.29{\scriptstyle\,\pm0.02}$ & $58.71{\scriptstyle\,\pm0.52}$ & $60.47{\scriptstyle\,\pm0.28}$ \\
 & Persistent & $20.46{\scriptstyle\,\pm0.17}$ & $8.32{\scriptstyle\,\pm0.02}$ & $59.03{\scriptstyle\,\pm0.58}$ & $60.79{\scriptstyle\,\pm0.29}$ \\
\rowcolor{paperbluebg}\textbf{ViMo (ours)} & Original & $15.70{\scriptstyle\,\pm0.07}$ & $6.80{\scriptstyle\,\pm0.02}$ & $73.25{\scriptstyle\,\pm0.29}$ & $69.26{\scriptstyle\,\pm0.17}$ \\
\rowcolor{paperbluebg} & Current & $18.53{\scriptstyle\,\pm0.17}$ & $7.72{\scriptstyle\,\pm0.05}$ & $64.40{\scriptstyle\,\pm0.14}$ & $64.10{\scriptstyle\,\pm0.18}$ \\
\rowcolor{paperbluebg} & Persistent & $19.04{\scriptstyle\,\pm0.18}$ & $7.95{\scriptstyle\,\pm0.04}$ & $62.68{\scriptstyle\,\pm0.23}$ & $63.10{\scriptstyle\,\pm0.24}$ \\
\bottomrule
\end{tabularx}
\end{table}

%% file: tables/components_final.tex
\begin{table}[htbp]
\centering\small\setlength{\tabcolsep}{4pt}
\caption{\textbf{Additional controls and prediction preservation.} Mean $\pm$ sample SD across three seeds. Deterioration counts queries whose mean non-wrist error exceeds the pretrained reference by at least 2~mm; the reference is shared across runs.}
\label{tab:components}
\begin{tabularx}{\linewidth}{@{}l*{6}{>{\raggedleft\arraybackslash}X}@{}}\toprule
&\multicolumn{3}{c}{DexYCB}&\multicolumn{3}{c}{HO3Dv3}\\
\cmidrule(lr){2-4}\cmidrule(l){5-7}
Model & Original & Current & Persistent & Original & Current & Persistent\\\midrule
\multicolumn{7}{l}{\textbf{(a) MPJPE (mm)}}\\
Pretrained model & $9.38$ & $16.04$ & $14.66$ & $15.96$ & $21.10$ & $20.81$\\
Current repeat & $9.32\pm0.06$ & $14.14\pm0.11$ & $12.94\pm0.13$ & $16.43\pm0.24$ & $20.91\pm0.28$ & $20.57\pm0.30$\\
History query & $9.17\pm0.26$ & $12.85\pm0.25$ & $12.04\pm0.15$ & $15.49\pm0.12$ & $18.30\pm0.19$ & $18.16\pm0.39$\\
ViMo w/o fusion & $9.36\pm0.10$ & $11.28\pm0.07$ & $11.48\pm0.07$ & $15.86\pm0.10$ & $18.01\pm0.19$ & $18.85\pm0.26$\\
ViMo & $9.31\pm0.09$ & $11.83\pm0.12$ & $11.71\pm0.06$ & $15.70\pm0.07$ & $18.53\pm0.17$ & $19.04\pm0.18$\\
\midrule\multicolumn{7}{l}{\textbf{(b) Deterioration (\%)}}\\
Current repeat & $0.35\pm0.04$ & $8.24\pm0.74$ & $8.06\pm0.89$ & $19.70\pm2.76$ & $19.86\pm0.77$ & $18.66\pm1.22$\\
History query & $6.49\pm1.81$ & $2.24\pm0.37$ & $5.91\pm0.36$ & $17.96\pm1.28$ & $11.46\pm0.67$ & $13.71\pm0.94$\\
ViMo w/o fusion & $1.11\pm0.05$ & $8.94\pm0.43$ & $13.18\pm0.94$ & $19.17\pm2.82$ & $16.08\pm0.41$ & $20.64\pm1.05$\\
ViMo & $0.22\pm0.03$ & $3.73\pm0.07$ & $6.22\pm0.31$ & $10.41\pm2.19$ & $9.11\pm0.22$ & $12.42\pm0.59$\\
\bottomrule\end{tabularx}
\end{table}

%% file: sec/S_history_diagnostics.tex
\label{sec:supp_history_diagnostics}
To examine the dependence on historical inputs, we vary their order, relevance, and availability while retaining the same model weights, current inputs, reference predictions, fusion coefficients, and query sets. Normal-history predictions and errors are first verified against the final ViMo results. Persistent-occlusion scores include only masked frames.

\noindent\textbf{Intervention Settings:}
Normal uses the two preceding observations. Swap exchanges their features while retaining the temporal embeddings at their original slots; queries with fewer than two available slots remain unchanged. Unrelated replaces history with consecutive observations from one hand trajectory in an independent physical recording, excluding other views of the same capture. Hand side, slot availability, and mask state are matched exactly. The replacement mapping is deterministic and shared across runs, without using predictions or ground truth. Recent only and Older only retain the respective slot, while Empty masks both. All interventions modify only the retrieved inputs, leaving the cache to store the actual observed features.

\input{tables/history_full_DexYCB}

\noindent\textbf{Metrics and Paired Comparisons:}
Table~\ref{tab:history_full} reports means and sample standard deviations across three seeds for 21-joint MPJPE and reflection-permitting official PA on both datasets. This PA convention differs from proper-rotation alignment in external DexYCB comparisons. Normal ViMo agrees numerically across conventions, but other variants need not. Deterioration (Det.) uses the 20 non-wrist joints, the same reference, and a 2~mm threshold. Original inputs and current-frame occlusion use 78,768 DexYCB and 20,137 HO3Dv3 queries; persistent scores use 38,208 and 7,550 damaged queries, respectively.

Table~\ref{tab:history_changes} reports intervention minus Normal on identical queries, summarized by means and sample standard deviations after within-seed subtraction. Error differences are measured in millimeters and deterioration differences in percentage points; negative values indicate improvement. Resampling follows Section~\ref{sec:supp_protocol}, treating physical recordings as independent units.

\input{tables/history_changes_DexYCB}

\noindent\textbf{Temporal Slot Order:}
The two-valid-slot subset contains 76,208 DexYCB and 20,111 HO3Dv3 queries under original inputs and current-frame occlusion, and all 38,208/7,550 persistent damaged queries. Swapping history changes current-frame occlusion MPJPE on DexYCB by approximately 0.02~mm. All other mean changes are below 0.01~mm in magnitude, indicating limited sensitivity to adjacent observation order.

\noindent\textbf{Historical Association:}
Unrelated history increases MPJPE in all six settings for every run, with all paired recording-level intervals above zero. Increases reach 28.46/30.77~mm on DexYCB/HO3Dv3 under current-frame occlusion and 24.52/27.44~mm under persistent occlusion. With availability and mask states matched, these results emphasize the need for correct historical association: current conditioning and fusion do not reliably reject unrelated observations.

\noindent\textbf{Partial and Empty History:}
Retaining only the recent frame changes current-frame occlusion MPJPE by less than 0.01~mm on either dataset, but increases persistent-occlusion error by 0.31/0.21~mm. Retaining only the older frame increases current-frame occlusion error on DexYCB by 0.25~mm, with a smaller effect on HO3Dv3. Both single-slot settings nevertheless achieve lower MPJPE than the pretrained model under masked inputs.

Removing both frames raises current-frame occlusion MPJPE to 15.85/21.02~mm from 11.83/18.53~mm under Normal. The residual is exactly zero, but adapted decoding and retained fusion still produce predictions distinct from the reference. Empty history thus weakens compensation while reducing deterioration under occlusion. Mean-head null attention is a softmax weight, not a calibrated probability of historical reliability.

%% file: tables/history_full_DexYCB.tex
\begin{table}[htbp]
\centering\small\setlength{\tabcolsep}{2.5pt}
\caption{\textbf{Historical input interventions.}}
\label{tab:history_full}
\begin{adjustbox}{max width=\linewidth}
\begin{tabular}{lrrrrrrrrr}\toprule
&\multicolumn{3}{c}{Original}&\multicolumn{3}{c}{Current occlusion}&\multicolumn{3}{c}{Persistent occlusion}\\
\cmidrule(lr){2-4}\cmidrule(lr){5-7}\cmidrule(lr){8-10}
Configuration & MPJPE & PA & Det. & MPJPE & PA & Det. & MPJPE & PA & Det.\\\midrule
\multicolumn{10}{l}{\textbf{DexYCB}}\\
Pretrained model & $9.38{\scriptstyle\,\pm0.00}$ & $4.38{\scriptstyle\,\pm0.00}$ & $0.00{\scriptstyle\,\pm0.00}$ & $16.04{\scriptstyle\,\pm0.00}$ & $6.04{\scriptstyle\,\pm0.00}$ & $0.00{\scriptstyle\,\pm0.00}$ & $14.66{\scriptstyle\,\pm0.00}$ & $6.06{\scriptstyle\,\pm0.00}$ & $0.00{\scriptstyle\,\pm0.00}$\\
\rowcolor{paperbluebg}
Normal (ViMo) & $9.31{\scriptstyle\,\pm0.09}$ & $4.35{\scriptstyle\,\pm0.02}$ & $0.22{\scriptstyle\,\pm0.03}$ & $11.83{\scriptstyle\,\pm0.12}$ & $5.15{\scriptstyle\,\pm0.04}$ & $3.73{\scriptstyle\,\pm0.07}$ & $11.71{\scriptstyle\,\pm0.06}$ & $5.41{\scriptstyle\,\pm0.03}$ & $6.22{\scriptstyle\,\pm0.31}$\\
Swap & $9.31{\scriptstyle\,\pm0.09}$ & $4.35{\scriptstyle\,\pm0.02}$ & $0.23{\scriptstyle\,\pm0.02}$ & $11.85{\scriptstyle\,\pm0.11}$ & $5.15{\scriptstyle\,\pm0.04}$ & $3.97{\scriptstyle\,\pm0.06}$ & $11.72{\scriptstyle\,\pm0.06}$ & $5.41{\scriptstyle\,\pm0.03}$ & $6.40{\scriptstyle\,\pm0.28}$\\
Unrelated & $9.90{\scriptstyle\,\pm0.13}$ & $4.38{\scriptstyle\,\pm0.03}$ & $11.76{\scriptstyle\,\pm0.40}$ & $40.28{\scriptstyle\,\pm1.44}$ & $7.34{\scriptstyle\,\pm0.12}$ & $88.69{\scriptstyle\,\pm0.93}$ & $36.24{\scriptstyle\,\pm1.51}$ & $7.07{\scriptstyle\,\pm0.11}$ & $88.41{\scriptstyle\,\pm1.19}$\\
Recent only & $9.32{\scriptstyle\,\pm0.09}$ & $4.35{\scriptstyle\,\pm0.02}$ & $0.23{\scriptstyle\,\pm0.03}$ & $11.82{\scriptstyle\,\pm0.12}$ & $5.15{\scriptstyle\,\pm0.04}$ & $3.36{\scriptstyle\,\pm0.06}$ & $12.02{\scriptstyle\,\pm0.06}$ & $5.49{\scriptstyle\,\pm0.03}$ & $8.17{\scriptstyle\,\pm0.03}$\\
Older only & $9.31{\scriptstyle\,\pm0.09}$ & $4.35{\scriptstyle\,\pm0.02}$ & $0.22{\scriptstyle\,\pm0.02}$ & $12.08{\scriptstyle\,\pm0.11}$ & $5.17{\scriptstyle\,\pm0.04}$ & $4.96{\scriptstyle\,\pm0.13}$ & $12.01{\scriptstyle\,\pm0.06}$ & $5.47{\scriptstyle\,\pm0.03}$ & $9.34{\scriptstyle\,\pm0.08}$\\
Empty & $9.40{\scriptstyle\,\pm0.03}$ & $4.33{\scriptstyle\,\pm0.01}$ & $0.54{\scriptstyle\,\pm0.35}$ & $15.85{\scriptstyle\,\pm0.11}$ & $5.99{\scriptstyle\,\pm0.01}$ & $0.78{\scriptstyle\,\pm0.52}$ & $14.51{\scriptstyle\,\pm0.10}$ & $6.02{\scriptstyle\,\pm0.01}$ & $0.69{\scriptstyle\,\pm0.49}$\\
\midrule
\multicolumn{10}{l}{\textbf{HO3Dv3}}\\
Pretrained model & $15.96{\scriptstyle\,\pm0.00}$ & $6.82{\scriptstyle\,\pm0.00}$ & $0.00{\scriptstyle\,\pm0.00}$ & $21.10{\scriptstyle\,\pm0.00}$ & $8.11{\scriptstyle\,\pm0.00}$ & $0.00{\scriptstyle\,\pm0.00}$ & $20.81{\scriptstyle\,\pm0.00}$ & $8.16{\scriptstyle\,\pm0.00}$ & $0.00{\scriptstyle\,\pm0.00}$\\
\rowcolor{paperbluebg}
Normal (ViMo) & $15.70{\scriptstyle\,\pm0.07}$ & $6.80{\scriptstyle\,\pm0.02}$ & $10.41{\scriptstyle\,\pm2.19}$ & $18.53{\scriptstyle\,\pm0.17}$ & $7.72{\scriptstyle\,\pm0.05}$ & $9.11{\scriptstyle\,\pm0.22}$ & $19.04{\scriptstyle\,\pm0.18}$ & $7.95{\scriptstyle\,\pm0.04}$ & $12.42{\scriptstyle\,\pm0.59}$\\
Swap & $15.70{\scriptstyle\,\pm0.07}$ & $6.80{\scriptstyle\,\pm0.02}$ & $10.47{\scriptstyle\,\pm2.18}$ & $18.53{\scriptstyle\,\pm0.17}$ & $7.72{\scriptstyle\,\pm0.05}$ & $9.19{\scriptstyle\,\pm0.19}$ & $19.04{\scriptstyle\,\pm0.18}$ & $7.95{\scriptstyle\,\pm0.04}$ & $12.46{\scriptstyle\,\pm0.58}$\\
Unrelated & $28.43{\scriptstyle\,\pm1.03}$ & $7.29{\scriptstyle\,\pm0.09}$ & $78.34{\scriptstyle\,\pm1.63}$ & $49.30{\scriptstyle\,\pm0.55}$ & $9.34{\scriptstyle\,\pm0.07}$ & $92.79{\scriptstyle\,\pm0.18}$ & $46.48{\scriptstyle\,\pm0.27}$ & $9.22{\scriptstyle\,\pm0.07}$ & $92.30{\scriptstyle\,\pm0.42}$\\
Recent only & $15.71{\scriptstyle\,\pm0.07}$ & $6.80{\scriptstyle\,\pm0.02}$ & $10.42{\scriptstyle\,\pm2.32}$ & $18.53{\scriptstyle\,\pm0.17}$ & $7.72{\scriptstyle\,\pm0.05}$ & $9.12{\scriptstyle\,\pm0.15}$ & $19.26{\scriptstyle\,\pm0.19}$ & $8.00{\scriptstyle\,\pm0.04}$ & $14.77{\scriptstyle\,\pm0.91}$\\
Older only & $15.70{\scriptstyle\,\pm0.07}$ & $6.80{\scriptstyle\,\pm0.02}$ & $10.52{\scriptstyle\,\pm2.20}$ & $18.53{\scriptstyle\,\pm0.17}$ & $7.72{\scriptstyle\,\pm0.05}$ & $9.30{\scriptstyle\,\pm0.12}$ & $19.19{\scriptstyle\,\pm0.20}$ & $7.99{\scriptstyle\,\pm0.05}$ & $14.55{\scriptstyle\,\pm0.53}$\\
Empty & $16.03{\scriptstyle\,\pm0.11}$ & $6.84{\scriptstyle\,\pm0.01}$ & $0.89{\scriptstyle\,\pm1.42}$ & $21.02{\scriptstyle\,\pm0.14}$ & $8.14{\scriptstyle\,\pm0.02}$ & $1.35{\scriptstyle\,\pm1.29}$ & $20.71{\scriptstyle\,\pm0.14}$ & $8.19{\scriptstyle\,\pm0.02}$ & $1.34{\scriptstyle\,\pm1.31}$\\
\bottomrule\end{tabular}
\end{adjustbox}
\end{table}

%% file: tables/history_changes_DexYCB.tex
\begin{table}[htbp]
\centering\small\setlength{\tabcolsep}{1.0pt}
\caption{\textbf{Paired changes under historical input interventions.}}
\label{tab:history_changes}
\begin{adjustbox}{max width=\linewidth}
\begin{tabular}{lrrrrrrrrr}\toprule
&\multicolumn{3}{c}{Original}&\multicolumn{3}{c}{Current occlusion}&\multicolumn{3}{c}{Persistent occlusion}\\
\cmidrule(lr){2-4}\cmidrule(lr){5-7}\cmidrule(lr){8-10}
Intervention & MPJPE & PA & Det. & MPJPE & PA & Det. & MPJPE & PA & Det.\\\midrule
\multicolumn{10}{l}{\textbf{DexYCB}}\\
Swap & $+0.00{\scriptstyle\,\pm0.00}$ & $+0.00{\scriptstyle\,\pm0.00}$ & $+0.01{\scriptstyle\,\pm0.00}$ & $+0.02{\scriptstyle\,\pm0.00}$ & $+0.00{\scriptstyle\,\pm0.00}$ & $+0.24{\scriptstyle\,\pm0.05}$ & $+0.00{\scriptstyle\,\pm0.00}$ & $+0.00{\scriptstyle\,\pm0.00}$ & $+0.18{\scriptstyle\,\pm0.04}$\\
Unrelated & $+0.59{\scriptstyle\,\pm0.22}$ & $+0.03{\scriptstyle\,\pm0.01}$ & $+11.54{\scriptstyle\,\pm0.42}$ & $+28.46{\scriptstyle\,\pm1.51}$ & $+2.19{\scriptstyle\,\pm0.15}$ & $+84.96{\scriptstyle\,\pm0.87}$ & $+24.52{\scriptstyle\,\pm1.56}$ & $+1.66{\scriptstyle\,\pm0.14}$ & $+82.19{\scriptstyle\,\pm1.44}$\\
Recent only & $+0.01{\scriptstyle\,\pm0.00}$ & $+0.00{\scriptstyle\,\pm0.00}$ & $+0.01{\scriptstyle\,\pm0.00}$ & $+0.00{\scriptstyle\,\pm0.00}$ & $+0.00{\scriptstyle\,\pm0.00}$ & $-0.36{\scriptstyle\,\pm0.04}$ & $+0.31{\scriptstyle\,\pm0.02}$ & $+0.08{\scriptstyle\,\pm0.00}$ & $+1.96{\scriptstyle\,\pm0.28}$\\
Older only & $+0.00{\scriptstyle\,\pm0.01}$ & $+0.00{\scriptstyle\,\pm0.00}$ & $+0.00{\scriptstyle\,\pm0.00}$ & $+0.25{\scriptstyle\,\pm0.01}$ & $+0.02{\scriptstyle\,\pm0.00}$ & $+1.24{\scriptstyle\,\pm0.12}$ & $+0.30{\scriptstyle\,\pm0.01}$ & $+0.06{\scriptstyle\,\pm0.00}$ & $+3.12{\scriptstyle\,\pm0.38}$\\
Empty & $+0.10{\scriptstyle\,\pm0.11}$ & $-0.02{\scriptstyle\,\pm0.01}$ & $+0.32{\scriptstyle\,\pm0.36}$ & $+4.02{\scriptstyle\,\pm0.05}$ & $+0.84{\scriptstyle\,\pm0.05}$ & $-2.95{\scriptstyle\,\pm0.57}$ & $+2.79{\scriptstyle\,\pm0.04}$ & $+0.61{\scriptstyle\,\pm0.04}$ & $-5.53{\scriptstyle\,\pm0.24}$\\
\midrule
\multicolumn{10}{l}{\textbf{HO3Dv3}}\\
Swap & $+0.00{\scriptstyle\,\pm0.00}$ & $+0.00{\scriptstyle\,\pm0.00}$ & $+0.06{\scriptstyle\,\pm0.01}$ & $+0.00{\scriptstyle\,\pm0.00}$ & $+0.00{\scriptstyle\,\pm0.00}$ & $+0.08{\scriptstyle\,\pm0.04}$ & $+0.00{\scriptstyle\,\pm0.00}$ & $+0.00{\scriptstyle\,\pm0.00}$ & $+0.04{\scriptstyle\,\pm0.20}$\\
Unrelated & $+12.73{\scriptstyle\,\pm0.97}$ & $+0.49{\scriptstyle\,\pm0.09}$ & $+67.93{\scriptstyle\,\pm1.25}$ & $+30.77{\scriptstyle\,\pm0.68}$ & $+1.62{\scriptstyle\,\pm0.03}$ & $+83.68{\scriptstyle\,\pm0.38}$ & $+27.44{\scriptstyle\,\pm0.09}$ & $+1.27{\scriptstyle\,\pm0.04}$ & $+79.88{\scriptstyle\,\pm0.91}$\\
Recent only & $+0.01{\scriptstyle\,\pm0.00}$ & $+0.00{\scriptstyle\,\pm0.00}$ & $+0.01{\scriptstyle\,\pm0.14}$ & $+0.01{\scriptstyle\,\pm0.00}$ & $+0.00{\scriptstyle\,\pm0.00}$ & $+0.01{\scriptstyle\,\pm0.06}$ & $+0.21{\scriptstyle\,\pm0.01}$ & $+0.05{\scriptstyle\,\pm0.00}$ & $+2.34{\scriptstyle\,\pm0.32}$\\
Older only & $+0.00{\scriptstyle\,\pm0.00}$ & $+0.00{\scriptstyle\,\pm0.00}$ & $+0.11{\scriptstyle\,\pm0.05}$ & $+0.01{\scriptstyle\,\pm0.00}$ & $+0.00{\scriptstyle\,\pm0.00}$ & $+0.20{\scriptstyle\,\pm0.09}$ & $+0.15{\scriptstyle\,\pm0.02}$ & $+0.03{\scriptstyle\,\pm0.00}$ & $+2.12{\scriptstyle\,\pm0.17}$\\
Empty & $+0.32{\scriptstyle\,\pm0.15}$ & $+0.04{\scriptstyle\,\pm0.02}$ & $-9.52{\scriptstyle\,\pm2.10}$ & $+2.50{\scriptstyle\,\pm0.10}$ & $+0.43{\scriptstyle\,\pm0.04}$ & $-7.76{\scriptstyle\,\pm1.48}$ & $+1.67{\scriptstyle\,\pm0.12}$ & $+0.23{\scriptstyle\,\pm0.03}$ & $-11.08{\scriptstyle\,\pm1.11}$\\
\bottomrule\end{tabular}
\end{adjustbox}
\end{table}

%% file: sec/S_mask_size.tex
\noindent\textbf{Occlusion Extent:}
To assess sensitivity to missing current evidence, mask side lengths are varied over 0, 48, 96, and 144 pixels in the same $256\times256$ reference crop. Mask centers, physical-image mapping, fill value, query sets, and unmasked history are unchanged. Queries are selected independently of reconstruction outcomes, using 16 uniformly spaced indices per DexYCB recording (2,560 queries) and 128 per HO3Dv3 camera sequence (1,664 queries across four captures). Startup queries are retained, and missing historical slots remain masked without substituting the current frame.

Predictions for 0- and 96-pixel masks come from the final evaluation, while the additional sizes use the same checkpoints, fusion coefficients, crops, and numerical precision. Repeating the original mask setting verifies feature extraction and predicted coordinates, and all sizes are evaluated on the same query subset. Bars report means and sample standard deviations across three seeds; paired intervals across captures or recordings are retained separately. This controlled variation measures sensitivity to mask size, rather than natural-object occlusion ratios or persistent historical occlusion.

\begin{figure}[H]
\centering
\begin{minipage}[t]{0.48\linewidth}
\vspace{0pt}
\centering
\includegraphics[width=\linewidth]{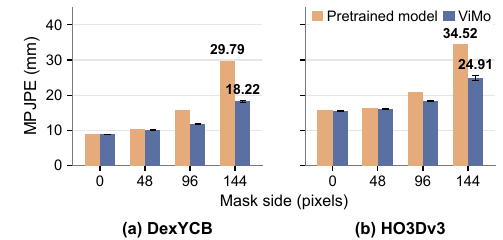}
\caption{\textbf{Sensitivity to occlusion extent.} Reconstruction errors across mask sizes on DexYCB and HO3Dv3.}
\label{fig:supp_mask_size}
\end{minipage}\hfill
\begin{minipage}[t]{0.48\linewidth}
\vspace{0pt}
\captionsetup{type=table}
\renewenvironment{table}[1][]{}{}
\input{tables/mask_size_diagnostic}
\end{minipage}
\end{figure}

Fig.~\ref{fig:supp_mask_size} and Table~\ref{tab:mask_size_diagnostic} summarize reconstruction errors and deterioration rates. As the mask grows, ViMo's error reduction from the pretrained model increases, reaching 11.57~mm on DexYCB and 9.61~mm on HO3Dv3 at a side length of 144 pixels. These gains indicate a larger contribution from history as current visual evidence diminishes, despite increasing absolute reconstruction errors. Since the reference also becomes less accurate at the largest mask size, a lower deterioration rate does not imply lower absolute error or preservation for every query.

%% file: tables/mask_size_diagnostic.tex
\begin{table}[htbp]\centering\small
\setlength{\tabcolsep}{3.5pt}
\caption{\textbf{Occlusion extent.} MPJPE (mm) and deterioration (\%); ViMo reports mean $\pm$ sample SD over three seeds.}
\label{tab:mask_size_diagnostic}
\begin{adjustbox}{max width=\linewidth}
\begin{tabular}{rrrr}\toprule
Side & Pretrained model & ViMo & Deterioration\\\midrule
\multicolumn{4}{c}{DexYCB}\\
0 & 8.90 & $8.86\pm0.06$ & $0.21\pm0.09$\\
48 & 10.48 & $10.02\pm0.09$ & $0.46\pm0.24$\\
96 & 15.85 & $11.82\pm0.13$ & $3.29\pm0.25$\\
144 & 29.79 & $18.22\pm0.23$ & $1.89\pm0.23$\\
\midrule
\multicolumn{4}{c}{HO3Dv3}\\
0 & 15.80 & $15.60\pm0.07$ & $11.12\pm2.37$\\
48 & 16.50 & $16.11\pm0.07$ & $12.90\pm2.09$\\
96 & 20.89 & $18.45\pm0.15$ & $9.42\pm0.63$\\
144 & 34.52 & $24.91\pm0.72$ & $5.21\pm0.96$\\
\bottomrule\end{tabular}
\end{adjustbox}\end{table}